\newif\ifarxiv
\arxivtrue

\documentclass{article}

\usepackage{microtype}
\usepackage{graphicx}
\usepackage{subcaption}
\usepackage{booktabs} 
\usepackage[table]{xcolor}
\usepackage{pifont}

\newcommand{\cmark}{\textcolor{green!60!black}{\ding{51}}}
\newcommand{\xmark}{\textcolor{red}{\ding{55}}}
\definecolor{oursrow}{RGB}{242,247,255}

\usepackage{hyperref}

\ifarxiv
  \usepackage[preprint]{icml2027}
  \makeatletter
  \renewcommand{\icmlcorrespondingauthor}[2]{%
    \gdef\icmlcorrespondingauthor@text{#1}%
  }
  \AtBeginDocument{%
    \renewcommand{\icmlcorrespondingauthor}[2]{%
      \gdef\icmlcorrespondingauthor@text{#1}%
    }%
  }
  \makeatother
  \hypersetup{
    pdftitle={Scorer-Constrained Residual Feature Adaptation for LiDAR Out-of-Distribution Detection},
    pdfauthor={Yuxing Liu, Yong Liu}
  }
\else
  \usepackage{icml2027}
  \hypersetup{
    pdftitle={Scorer-Constrained Residual Feature Adaptation for LiDAR Out-of-Distribution Detection},
    pdfauthor={Anonymous Authors}
  }
\fi

\usepackage{amsmath}
\usepackage{amssymb}
\usepackage{mathtools}
\usepackage{amsthm}

\usepackage[capitalize,noabbrev]{cleveref}

\theoremstyle{plain}

\theoremstyle{definition}

\theoremstyle{remark}

\usepackage[textsize=tiny]{todonotes}

\icmltitlerunning{Scorer-Constrained Residual Feature Adaptation for LiDAR Out-of-Distribution Detection}

\begin{document}

\twocolumn[
  \icmltitle{Scorer-Constrained Residual Feature Adaptation for LiDAR Out-of-Distribution Detection}

  \ifarxiv
    \icmlsetsymbol{corr}{*}

    \begin{icmlauthorlist}
      \icmlauthor{Yuxing Liu}{buct}
      \icmlauthor{Yong Liu}{buct,corr}
    \end{icmlauthorlist}

    \icmlaffiliation{buct}{Beijing University of Chemical Technology, Beijing, China}
    \icmlcorrespondingauthor{Yong Liu}{}
  \else
    \begin{icmlauthorlist}
      \icmlauthor{Anonymous Authors}{anon}
    \end{icmlauthorlist}

    \icmlaffiliation{anon}{Anonymous Institution, Anonymous City, Anonymous Region, Anonymous Country}
  \fi

  \icmlkeywords{LiDAR Out-of-Distribution Detection, Anomaly Segmentation, Autonomous Driving, Parameter-Efficient Adaptation}

  \vskip 0.3in
]

\printAffiliationsAndNotice{}

\begin{abstract}
Point-wise 3D LiDAR out-of-distribution (OOD) detection identifies unknown
hazards for safe autonomous driving, yet improving pretrained detectors
without degrading semantic segmentation or duplicating feature extraction
remains challenging. Freezing the backbone and semantic head preserves
semantics, but leaves adaptation facing sensing-induced geometric
incompleteness and covariate shortcuts from biased synthetic Outlier
Exposure (OE). We propose Residual Feature Adaptation (RFA), a
scorer-constrained framework that also freezes the OOD scorer, refining
anomaly detection solely via zero-initialized feature residuals at the
scorer's input. RFA couples a Context Adapter---aggregating multi-scale 3D
context via parallel dilated sparse convolutions---with Debiased OE, which
uses range-aware placement, distance scaling, and reflectance resampling to
suppress spatial and attribute shortcuts. Across NDP and LIDO, RFA adds only
0.27--0.35\,M parameters with strictly zero semantic degradation
($\Delta\mathrm{mIoU}=0.00$), reducing STU test FPR@95 by 43.9\% (to 1.85\%)
and 33.3\% (to 22.87\%) to achieve state-of-the-art FPR@95 on STU alongside
consistent gains on SemanticKITTI-OOD.
\end{abstract}

\begin{figure}[t]
    \centering
    \includegraphics[width=\linewidth]{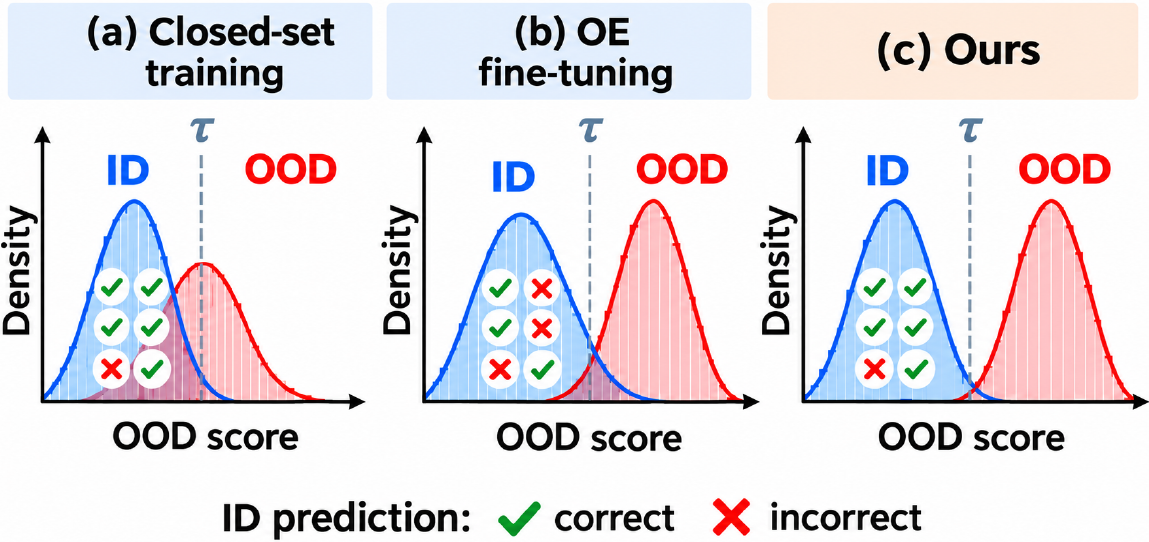}
    \vspace{-2mm}
    \caption{
    \textbf{Decoupling OOD adaptation from semantic prediction.}
    (a) Closed-set training does not explicitly enforce ID--OOD score separation.
    (b) OE fine-tuning can improve separation, but updating shared features may also change semantic predictions.
    (c) RFA adapts the OOD representation while keeping the semantic prediction pathway unchanged.
    Distributions are schematic.
    }
    \label{fig:motivation}
    \vspace{-4mm}
\end{figure}
\section{Introduction}

3D LiDAR semantic segmentation is fundamental to autonomous driving, assigning
each 3D point in a scan to a predefined set of known categories such as
vehicles, pedestrians, and roads~\citep{behley2019semantickitti,zhu2021cylindrical,caesar2020nuscenes}.
In real-world driving, however, vehicles inevitably encounter unexpected
hazards---such as fallen cargo, road debris, or stray animals---that fall
outside these training categories. Because standard segmentation models must
label every point as one of the known classes, they silently misclassify
unknown objects as normal scene elements, posing severe safety
risks~\citep{nekrasov2025spotting,yang2024generalized}.
Point-wise out-of-distribution (OOD) detection addresses this issue by
estimating an anomaly score for each point to separate unknown hazards
from known in-distribution (ID) structures.

Deriving OOD scores solely from closed-set predictions, such as maximum-logit
confidence~\citep{hendrycks2022scaling} or predictive
entropy~\citep{blum2019fishyscapes}, often yields weak ID--OOD separation
because the model receives no explicit supervision on anomalies. Outlier
Exposure (OE) improves discrimination through synthetic anomalies, yet
fine-tuning shared representations risks distorting pretrained semantic
features and degrading segmentation accuracy. Conversely, deploying an
independent OOD network avoids semantic interference at the cost of
duplicating 3D feature extraction, adding inference latency and memory
overhead. These trade-offs motivate lightweight OOD adaptation that sharpens
anomaly detection while strictly preserving semantic predictions without
redundant computation (Figure~\ref{fig:motivation}).

It is tempting to freeze the pretrained backbone and semantic head while
training an auxiliary OOD module to guarantee unchanged semantic
predictions~\citep{liu2023residual,li2025relative}.
However, effective adaptation under this constraint faces two fundamental
challenges. First, \emph{sensing-induced geometric incompleteness}: LiDAR
point clouds are inherently sparse and non-uniform, with point density
dropping sharply with distance~\citep{behley2019semantickitti,zhu2021cylindrical}.
Once the backbone is frozen, its fixed point features cannot be updated to
recover missing geometric context for distinguishing unknown objects from
complex normal structures, making external 3D context essential. Second,
\emph{the open-world intractability of exhausting real-world anomalies}:
because all possible unknown objects cannot be enumerated during training,
adaptation must rely on synthetic OE. Yet existing road-surface deformation
pipelines favor dense near-range regions and retain original surface
reflectance~\citep{li2026neural}, creating covariate shortcuts that encourage
models to exploit synthesis-specific statistics rather than transferable
geometric cues.

Under such incomplete and biased synthetic supervision, adapting atop a frozen
backbone creates a dilemma: training an independent OOD head requires learning
a scoring rule from scratch, whereas fine-tuning the pretrained scorer risks
warping its established discriminative structure toward synthetic shortcuts.
Our key insight is that limited OOD discrimination often stems from missing
contextual evidence in the frozen input features rather than an inadequate
pretrained scorer. This motivates a \emph{scorer-constrained} principle: keep
both the pretrained representations and the scoring rule fixed while
correcting only their missing discriminative evidence. Zero-initialized,
regularized feature residuals naturally realize this principle---injecting
additive corrections directly at the frozen scorer's input anchors adapted
features to pretrained representations and interprets external 3D context
through the existing feature-to-score mapping, biasing learning toward
targeted refinements instead of wholesale shifts.

Based on this insight, we propose \textbf{Residual Feature Adaptation (RFA)},
a lightweight framework for enhancing pretrained LiDAR OOD detectors such as
NDP~\citep{li2026neural} and LIDO~\citep{mosco2026learning}. RFA freezes the
backbone, semantic head, and OOD scorer, combining two tightly coupled
components: a \textbf{Context Adapter}, which aggregates multi-scale 3D
geometric context from frozen backbone features via parallel dilated sparse
convolutions to predict zero-initialized feature residuals, and
\textbf{Debiased OE}, which extends road-surface
deformation~\citep{li2026neural} with range-aware placement, distance-dependent
scaling, and reflectance intensity resampling to suppress spatial and attribute
shortcuts. Together, the Context Adapter constrains \emph{how} representations
are refined while Debiased OE improves \emph{what} supervision drives that
refinement.

We evaluate RFA on STU~\citep{nekrasov2025spotting} and
SemanticKITTI-OOD~\citep{mosco2026learning,behley2019semantickitti} across NDP
and LIDO. On the STU test set, RFA cuts FPR@95 from 3.30\% to 1.85\% for NDP
(43.9\% relative) and from 34.29\% to 22.87\% for LIDO (33.3\% relative), while
improving all metrics across Single and Multi settings on SemanticKITTI-OOD.
Our main contributions are threefold:
\begin{itemize}
    \item We propose \textbf{Residual Feature Adaptation (RFA)}, a
    scorer-constrained framework that freezes the pretrained backbone,
    semantic head, and OOD scorer, paired with a \textbf{Context Adapter}
    that mitigates sensing-induced geometric incompleteness by injecting
    multi-scale 3D context via zero-initialized feature residuals.

    \item We introduce \textbf{Debiased OE}, a synthetic supervision
    pipeline that extends road-surface deformation with range-aware
    placement, distance-dependent scaling, and reflectance intensity
    resampling to suppress spatial and attribute shortcuts under
    open-world supervision constraints.

\item Extensive experiments across two distinct OOD paradigms (NDP
and LIDO) demonstrate that RFA achieves state-of-the-art FPR@95 on
STU and consistent cross-benchmark gains on SemanticKITTI-OOD with
strictly zero semantic degradation ($\Delta\mathrm{mIoU}=0.00$) using
only 0.27--0.35\,M trainable parameters.
\end{itemize}

\section{Related Work}
\label{sec:relate_work}

\subsection{LiDAR Out-of-Distribution Detection}

3D LiDAR OOD detection identifies points outside known semantic
categories~\citep{yang2024generalized,li2025outofdistribution}, building on
point-based~\citep{qi2017pointnetb},
transformer~\citep{zhao2021point,wu2022point,wu2024point},
range-view~\citep{wu2018squeezeseg,milioto2019rangenet}, and sparse voxel
backbones~\citep{tang2020searching,zhang2020polarnet,zhu2021cylindrical}.
Post-hoc methods score closed-set outputs via confidence, uncertainty, feature
distance, or
energy~\citep{hendrycks2017a,liang2018enhancing,lee2018a,liu2020energybased,huang2021on},
whereas learning-based approaches use synthetic objects, point-wise abstention,
or adversarial prototypes~\citep{cen2022openworld,xu2025lion,li2023openset}.
On real road hazards such as STU~\citep{nekrasov2025spotting}, recent detectors
span distinct paradigms: REL~\citep{li2025relative} and
NDP~\citep{li2026neural} learn energy and distribution-aware scorers from
synthetic outliers, whereas LIDO~\citep{mosco2026learning} learns solely from
ID features. Most recently, COVAL~\citep{yang2026coval} applies counterfactual
visibility intervention during full-backbone training to model occlusion; in
contrast, RFA freezes pretrained detectors to preserve per-class semantics
($\Delta\mathrm{mIoU}=0.00$) and targets sparse, far-range geometric
incompleteness where occlusion cues weaken.

\begin{figure*}[t]
    \centering
    \includegraphics[width=\textwidth]{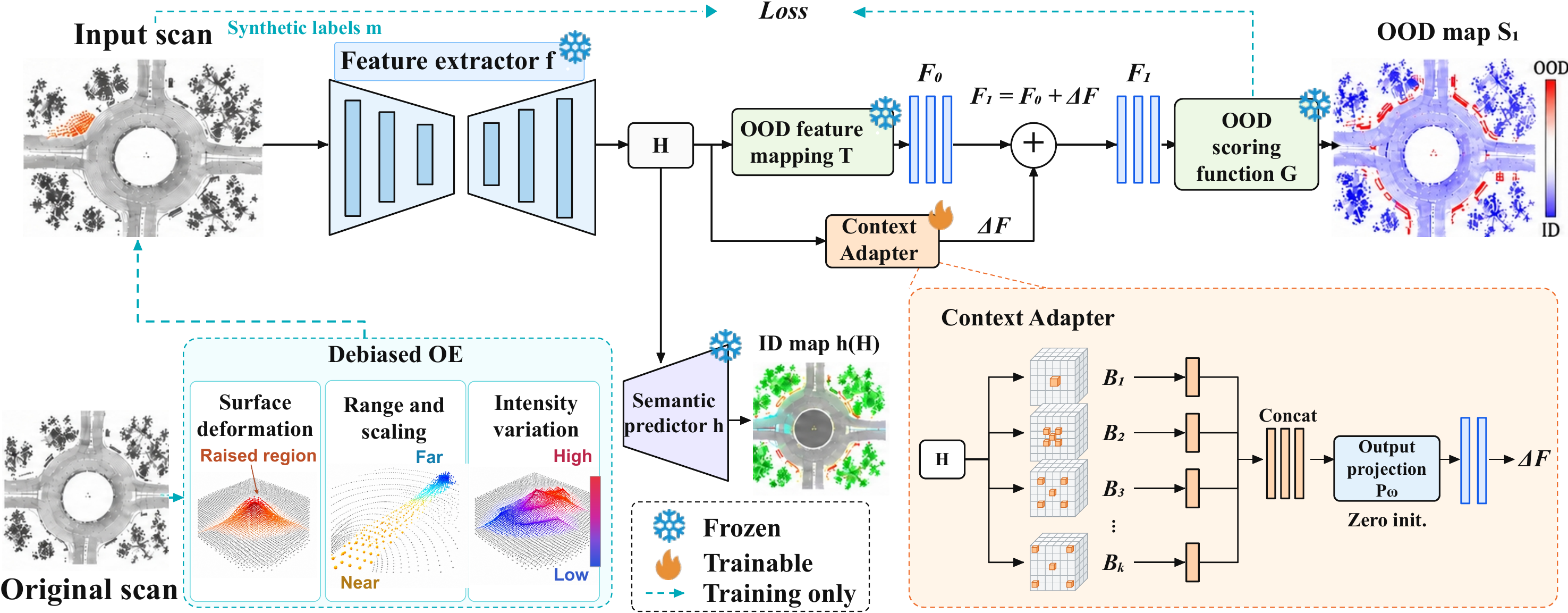}
    \vspace{-5mm}
\caption{
\textbf{Overview of the RFA framework.}
During training, Debiased OE generates range-balanced, reflectance-resampled
synthetic anomalies and supervision masks from normal scans.
The Context Adapter aggregates multi-scale 3D context from frozen backbone
features and predicts a zero-initialized residual $\Delta F$ directly at the
frozen OOD scorer's input.
}
    \label{fig:framework}
    \vspace{-3mm}
\end{figure*}

Because open-world anomalies cannot be exhausted during training, Outlier
Exposure relies on proxy supervision~\citep{hendrycks2019deep}. Prior works
explore virtual outliers in 2D or feature
spaces~\citep{du2022vos,wang2023learning,wang2023outofdistribution,zheng2023outofdistribution},
and 3D synthesis via object rescaling~\citep{cen2022openworld}, diversified
objects~\citep{xu2025lion}, Point Raise~\citep{li2025relative}, and Perlin
surface deformation~\citep{li2026neural}. To counter near-range and reflectance
shortcuts in surface deformation, Debiased OE introduces range-aware placement,
distance-dependent scaling, and intensity resampling.

\subsection{Frozen-Backbone and Residual Adaptation}

To prevent semantic degradation, RPL~\citep{liu2023residual} learns 2D residual
features atop a frozen segmentation network routed through the semantic
classifier, while other methods attach separate unknown-estimation
heads~\citep{nayal2025a} or train an OOD projector atop a frozen LiDAR
backbone~\citep{li2025relative}. However, learning a new scoring rule from
scratch remains vulnerable to synthetic shortcuts, and frozen single-point
features still lack 3D context. In contrast, RFA adopts a scorer-constrained
design: the Context Adapter aggregates multi-scale sparse geometric context and
injects zero-initialized residuals directly into the \emph{frozen} OOD scorer,
preserving both semantics and the pretrained scoring rule.

\section{Method}
\label{sec:method}

RFA augments a frozen pretrained LiDAR OOD detector with a trainable
Context Adapter. Under our scorer-constrained design, the Context
Adapter aggregates multi-scale 3D context from frozen backbone features
to predict an additive correction at the frozen OOD scorer's input,
while the semantic predictor reads the original features unchanged.
After formulating the adaptation problem (Section~\ref{sec:problem}),
we describe how Debiased OE mitigates spatial and attribute shortcuts
during anomaly synthesis (Section~\ref{sec:lsoe}). We then present the
Context Adapter and residual injection mechanism (Section~\ref{sec:sra}),
followed by the training objective and inference procedure
(Section~\ref{sec:lra}).

\subsection{Problem Formulation}
\label{sec:problem}

We consider point-wise OOD detection for LiDAR semantic
segmentation.
Given a scan $\mathcal{P}=\{\mathbf{p}_i\}_{i=1}^{N}$, where each
point $\mathbf{p}_i=(\mathbf{x}_i, I_i)$ comprises 3D coordinates
$\mathbf{x}_i=(x_i,y_i,z_i)\in\mathbb{R}^3$ and reflectance intensity
$I_i$, a pretrained baseline assigns each point a semantic label
$\hat{y}_i\in\mathcal{C}_{\mathrm{ID}}$ and an anomaly score $s_i^0$.
Here, $\mathcal{C}_{\mathrm{ID}}$ denotes the set of known
in-distribution semantic categories, and points outside
$\mathcal{C}_{\mathrm{ID}}$ are considered OOD.

An adapted detector produces an anomaly score
$s_i=S_{\omega}(\mathcal{P})_i$, where $S_{\omega}$ denotes
the adapted scoring function parameterized by the learnable
adapter parameters $\omega$.
Larger values indicate stronger OOD evidence:
\begin{equation}
    D_{\omega}(\mathbf{p}_i;\mathcal{P})
    =
    \begin{cases}
        \mathrm{ID},  & s_i<\tau, \\
        \mathrm{OOD}, & s_i\geq\tau,
    \end{cases}
    \label{eq:ood_decision}
\end{equation}
where $D_{\omega}$ denotes the binary detection function
and $\tau$ is the detection threshold.

Our goal is to improve ID--OOD separation while strictly preserving
the baseline's semantic predictions:
\begin{equation}
    \hat{y}_i^{\mathrm{adapt}}(\mathcal{P})
    =
    \hat{y}_i^{\mathrm{base}}(\mathcal{P}),
    \qquad \forall i,
    \label{eq:semantic_preservation}
\end{equation}
where $\hat{y}_i^{\mathrm{adapt}}$ and $\hat{y}_i^{\mathrm{base}}$
denote the semantic predictions of the adapted detector and the
original baseline, respectively.
Freezing the original computation guarantees
Eq.~\eqref{eq:semantic_preservation}, but also retains its existing
OOD scoring errors.
RFA therefore learns scorer-constrained feature corrections for the
frozen OOD scorer using normal training scans
$\mathcal{D}_{\mathrm{ID}}$ and synthetic outliers, without real
evaluation OOD annotations.

\subsection{Debiased Outlier Exposure}
\label{sec:lsoe}

Debiased OE takes a training scan $\mathcal{P}$ and its valid road
points $\mathcal{P}_{\mathrm{road}}$ as input, returning a transformed
scan $\widetilde{\mathcal{P}}$ and a binary mask $\mathbf{m}$ marking
the modified points.
The transformed scan serves as network input, while $\mathbf{m}$ is
used only to construct training targets.
Building on the Perlin-based deformation of NDP~\citep{li2026neural},
Debiased OE comprises two stages: \emph{patch placement and deformation}
mitigates spatial and attribute shortcuts in synthetic anomalies, and
\emph{point-to-voxel target conversion} maps $\mathbf{m}$ into
voxel-level supervision for adapter training.

\noindent\textbf{Patch placement and deformation.}
Algorithm~\ref{alg:lsoe} operates on points before voxelization.
To counter near-range density bias, we sample a road-point center
$\mathbf{c}\in\mathbb{R}^3$ from $\mathcal{P}_{\mathrm{road}}$ using
range-dependent weights, and determine the patch radius $\rho(r)$ and
vertical displacement scale $a(r)$ from its sensor distance
$r=\|(c_x,c_y)\|_2$.
Within the patch, we evaluate a normalized Perlin noise
field~\citep{perlin1985an} via fractional Brownian motion (fBm), retain
the largest connected region above the quantile threshold $q$, and
displace selected points vertically according to their noise
responses.
To suppress reflectance attribute shortcuts, we further resample the
intensity of each selected point from a clipped log-normal
distribution, leaving horizontal coordinates and all unselected points
unchanged.

\begin{algorithm}[t]
\small
\caption{Debiased Outlier Exposure (Debiased OE)}
\label{alg:lsoe}
\begin{algorithmic}[1]
\REQUIRE Scan $\mathcal{P}$, valid road points $\mathcal{P}_{\mathrm{road}}$
\ENSURE Transformed scan $\widetilde{\mathcal{P}}$, point mask $\mathbf{m}$
\STATE $\widetilde{\mathcal{P}}\gets\mathcal{P}$,
       $\mathbf{m}\gets\mathbf{0}$
\STATE Sample road-point center $\mathbf{c}=(c_x,c_y,c_z)$ from
       $\mathcal{P}_{\mathrm{road}}$ using range-dependent weights
\STATE $r\gets\|(c_x,c_y)\|_2$
\STATE $\mathcal{Q}\gets
       \{i:\|\mathbf{x}_i-\mathbf{c}\|_2\leq\rho(r)\}$
\STATE Evaluate normalized fBm Perlin responses $\eta_i\in[0,1]$ on $\mathcal{Q}$
\STATE $t\gets\operatorname{Quantile}
       (\{\eta_i\}_{i\in\mathcal{Q}},q)$
\STATE $\mathcal{R}\gets\{i\in\mathcal{Q}:\eta_i\geq t\}$;
       rescale $\{\eta_i\}_{i\in\mathcal{R}}$ to $g_i\in[0,1]$
\STATE $\mathcal{R}\gets\operatorname{LargestCC}
       (\mathcal{G}_{\mathrm{patch}}[\mathcal{R}])$
\FOR{$i\in\mathcal{R}$}
    \STATE $\widetilde{z}_i\gets z_i+a(r)g_i$
    \STATE $u_i\sim\operatorname{LogNormal}(\mu_I,\sigma_I^2)$
    \STATE $\widetilde{I}_i\gets
           \operatorname{clip}(u_i,I_{\min},I_{\max})$
    \STATE $m_i\gets 1$
\ENDFOR
\STATE \textbf{return} $\widetilde{\mathcal{P}},\mathbf{m}$
\end{algorithmic}
\vspace{-1mm}
\end{algorithm}

\noindent\textbf{From point masks to voxel targets.}
In Algorithm~\ref{alg:lsoe}, $\mathcal{G}_{\mathrm{patch}}$ is the
local point-neighborhood graph.
After voxelizing $\widetilde{\mathcal{P}}$, we use point-to-voxel
assignments to convert $\mathbf{m}$ into voxel targets.
Any voxel containing a valid modified point receives an OOD target,
even if it also contains ID points.
For remaining voxels, ID targets follow the original semantic labels
under the baseline's validity rules, excluding unlabeled and
out-of-range points.
Parameterizations of the range weights, $\rho(r)$, $a(r)$, $q$,
$\mathcal{G}_{\mathrm{patch}}$, and intensity resampling are detailed
in Appendix~\ref{app:lsoe}.

\subsection{Context Adapter}
\label{sec:sra}

To adapt OOD scoring without altering semantic predictions, RFA
applies a feature correction exclusively to the OOD pathway
(Figure~\ref{fig:framework}).
The Context Adapter takes the frozen backbone's voxel features
$\mathbf{H}$ and predicts a residual $\Delta\mathbf{F}$ aligned with
the baseline OOD features $\mathbf{F}_0$ in both voxel coordinates and
channel dimension, while the frozen semantic predictor $h$ continues
to read $\mathbf{H}$ directly.

\noindent\textbf{Spatial Context Aggregation.}
To mitigate sensing-induced geometric incompleteness in frozen sparse
features, the Context Adapter employs $K$ parallel branches comprising
a pointwise projection and multiple dilated sparse convolutions with
distinct dilation rates. The pointwise branch preserves voxel-wise
cues, while the dilated branches aggregate neighboring 3D surface
geometry across multiple receptive fields. We denote the output of
branch $k$ by $\mathcal{B}_k(\mathbf{H})$.

\noindent\textbf{Residual Projection.}
We concatenate the branch outputs along the channel dimension and
project them to the baseline OOD feature dimension:
\begin{equation}
    \Delta\mathbf{F}
    =
    \mathcal{P}_{\omega}
    \left(
        [\mathcal{B}_{1}(\mathbf{H});
         \ldots;
         \mathcal{B}_{K}(\mathbf{H})]
    \right),
    \label{eq:sra}
\end{equation}
where $\mathcal{P}_{\omega}$ denotes the output projection and
$\omega$ collects the learnable parameters of the Context Adapter.

In parallel, the frozen baseline maps $\mathbf{H}$ to its original
scoring features $\mathbf{F}_0$ and scores $\mathbf{S}_0$:
\begin{equation}
    \mathbf{F}_0=\mathcal{T}(\mathbf{H}),
    \qquad
    \mathbf{S}_0=\mathcal{G}(\mathbf{F}_0),
    \label{eq:base_pathway}
\end{equation}
where $\mathcal{T}$ is the frozen OOD feature mapping and
$\mathcal{G}$ is the frozen OOD scoring function.
We inject $\Delta\mathbf{F}$ directly at the scorer input:
\begin{equation}
    \mathbf{F}_1=\mathbf{F}_0+\Delta\mathbf{F},
    \qquad
    \mathbf{S}_1=\mathcal{G}(\mathbf{F}_1).
    \label{eq:residual_adaptation}
\end{equation}
We zero-initialize $\mathcal{P}_{\omega}$ so that
$\mathbf{F}_1=\mathbf{F}_0$ and $\mathbf{S}_1=\mathbf{S}_0$ at
initialization. Anchoring $\mathbf{F}_1$ to $\mathbf{F}_0$ while
freezing $\mathcal{G}$ enforces our scorer-constrained principle:
newly aggregated 3D context is interpreted through the pretrained
feature-to-score mapping rather than a newly learned scoring rule.
Section~\ref{sec:ablation} validates this adaptation interface and the
role of spatial context.

\subsection{Training Objective and Inference}
\label{sec:lra}

During training, the frozen extractor processes the transformed scan
$\widetilde{\mathcal{P}}$ generated by Debiased OE to produce
$\mathbf{H}=f(\widetilde{\mathcal{P}})$.
Keeping the baseline fixed, we optimize the Context Adapter with
\begin{equation}
    \mathcal{L}
    =
    \mathcal{L}_{\mathrm{ID}}
    + \lambda_{\mathrm{ood}}\mathcal{L}_{\mathrm{OOD}}
    + \lambda_{\mathrm{res}}\mathcal{L}_{\mathrm{res}}.
    \label{eq:training}
\end{equation}
Throughout this section, $\langle q_v\rangle_{\mathcal{A}}$ denotes
the mean of $q_v$ over voxel set $\mathcal{A}$; loss weights and
sampling budgets are detailed in Section~\ref{sec:exp_setup}.
Across scoring paradigms, $\mathcal{L}_{\mathrm{ID}}$ anchors normal
regions to detached baseline OOD responses, while
$\mathcal{L}_{\mathrm{OOD}}$ increases the frozen scorer's anomaly
response on synthetic outliers.

\noindent\textbf{ID Response Consistency.}
On sampled ID voxels $\mathcal{V}_{\mathrm{ID}}$,
$\mathcal{L}_{\mathrm{ID}}$ matches the adapted OOD pathway's outputs
(from $\mathbf{F}_1$) to detached baseline responses (from
$\mathbf{F}_0$) on the same transformed scan, preventing OOD score
drift on normal structures.
For the logit-based instantiation (NDP), this constrains the frozen
scorer's pre-energy logits via pseudo-label cross-entropy and squared
entropy matching.

\begin{figure*}[t]
    \centering
    \includegraphics[width=\textwidth]{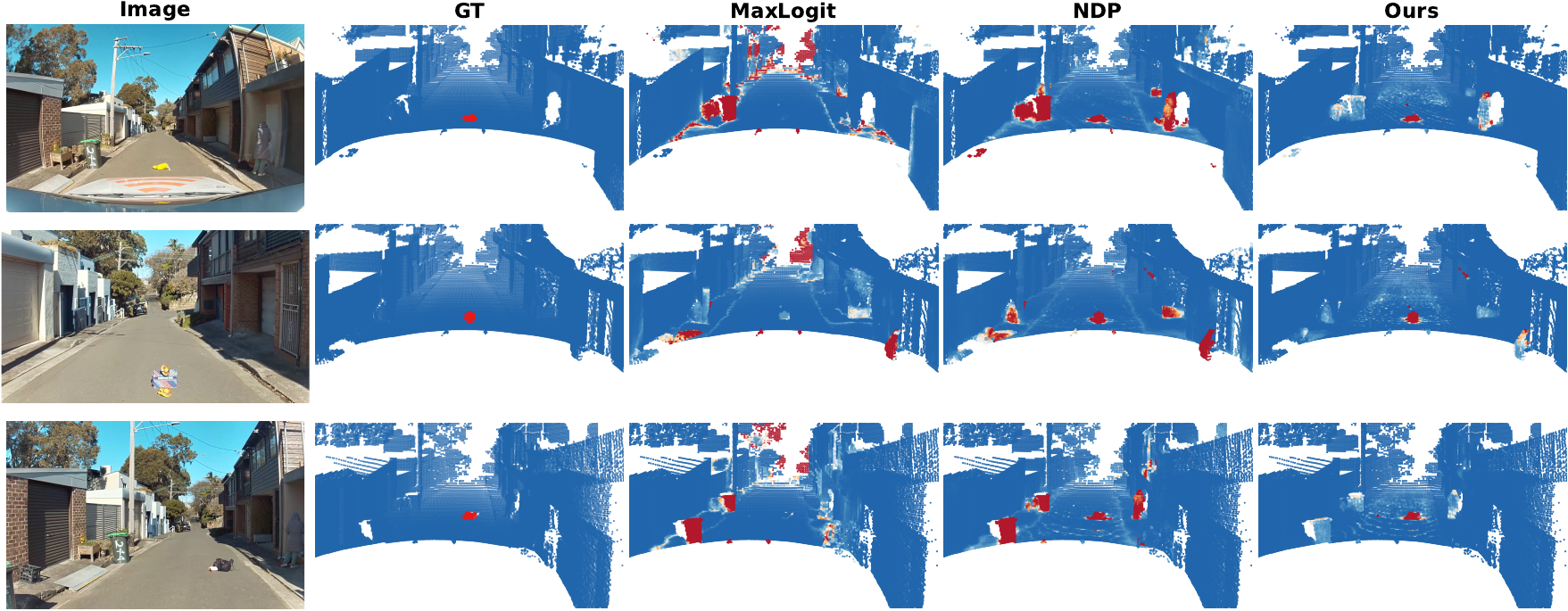}
    \caption{
        \textbf{Qualitative comparison on STU.}
        From left to right: reference image, ground-truth anomaly
        labels (GT), and predictions from MaxLogit, NDP, and
        NDP + RFA (Ours).
        \textcolor{red}{Red} indicates higher anomaly scores (OOD),
        and \textcolor{blue}{blue} indicates lower scores (ID).
    }
    \label{fig:stu_qualitative}
\end{figure*}

\noindent\textbf{Synthetic OOD Supervision.}
On sampled OOD voxels $\mathcal{V}_{\mathrm{OOD}}$, we supervise
$\mathbf{F}_1$ directly through the frozen scorer.
For the logit-based instantiation, where $\mathbf{z}_v$ denotes the
logits obtained from $\mathbf{F}_1$ inside the frozen scorer,
\begin{equation}
    \mathcal{L}_{\mathrm{OOD}}
    =
    \left\langle
        [\operatorname{LSE}(\mathbf{z}_v)]_+
    \right\rangle_{\mathcal{V}_{\mathrm{OOD}}},
    \label{eq:loss_ood}
\end{equation}
where $\operatorname{LSE}(\mathbf{z})=\log\sum_c\exp(z_c)$ and
$[x]_+=\max(0,x)$.
This hinge objective penalizes positive log-sum-exp responses on
synthetic anomalies, increasing their energy-based anomaly scores.
For the feature-based instantiation (LIDO), RFA applies the same
logit-level ID consistency (with normalized entropy) and
log-sum-exp OOD hinge objective, combined with
SmoothL1~\citep{girshick2015fast} score-scale anchoring against
detached baseline scores; exact detector-specific formulations are
detailed in Appendix~\ref{app:losses}.

\noindent\textbf{Residual Regularization.}
To bias adaptation toward targeted refinements rather than wholesale
representation shifts, we penalize the residual norm across the entire
sparse voxel support $\mathcal{V}$, including unsampled voxels:
\begin{equation}
    \mathcal{L}_{\mathrm{res}}
    =
    \frac{1}{C}
    \left\langle
        \|\Delta\mathbf{F}_v\|_2^2
    \right\rangle_{\mathcal{V}},
    \label{eq:loss_res}
\end{equation}
where $C$ is the residual feature dimension.

\noindent\textbf{Inference.}
Given an unmodified scan $\mathcal{P}$, the frozen extractor computes
$\mathbf{H}=f(\mathcal{P})$ once.
The Context Adapter predicts $\Delta\mathbf{F}$ for every active voxel
without requiring an OOD mask, the frozen scorer evaluates
$\mathbf{S}_1=\mathcal{G}(\mathbf{F}_0+\Delta\mathbf{F})$, and each
point inherits its voxel's score for thresholding via
Eq.~\eqref{eq:ood_decision}.
In parallel, the frozen semantic predictor outputs $h(\mathbf{H})$,
strictly matching the baseline. Debiased OE is used only during
training and discarded at inference.

\section{Experiments}
\label{sec:exper}

\begin{table*}[t]
\centering
\caption{
\textbf{Point-level anomaly segmentation performance on the STU dataset.}
Aux.\ OOD indicates whether auxiliary OOD samples are used during training.
All metrics are reported in percent.
Bold indicates the best result in each column. Prior baseline results follow~\citep{nekrasov2025spotting,li2026neural,mosco2026learning}, while LIDO and NDP are evaluated from official checkpoints.}
\label{tab:stu_main}
\setlength{\tabcolsep}{4.8pt}
\renewcommand{\arraystretch}{1.08}
\small
\begin{tabular}{@{}lccccccc@{}}
\toprule
& & \multicolumn{3}{c}{Validation Set}
& \multicolumn{3}{c}{Test Set} \\
\cmidrule(lr){3-5}
\cmidrule(lr){6-8}
Method
& Aux.\ OOD
& AUROC $\uparrow$
& FPR@95 $\downarrow$
& AP $\uparrow$
& AUROC $\uparrow$
& FPR@95 $\downarrow$
& AP $\uparrow$ \\
\midrule
MC Dropout~\citep{gal2016dropout}
& \xmark
& 65.76 & 79.82 & 0.17
& 61.51 & 82.37 & 0.11 \\

RbA~\citep{nayal2023rba}
& \xmark
& 73.00 & 100.00 & 1.64
& 66.38 & 100.00 & 0.81 \\

Max Logit~\citep{hendrycks2022scaling}
& \xmark
& 87.27 & 68.76 & 2.02
& 84.53 & 81.49 & 0.95 \\

Void Classifier~\citep{blum2021the}
& \cmark
& 89.77 & 79.50 & 2.62
& 85.99 & 78.60 & 3.92 \\

Deep Ensemble~\citep{lakshminarayanan2017simple}
& \xmark
& 90.93 & 37.34 & 6.94
& 86.74 & 58.05 & 5.17 \\

REL~\citep{li2025relative}
& \cmark
& 97.85 & 9.60 & 10.68
& 96.26 & 21.69 & 10.17 \\
\midrule
LIDO~\citep{mosco2026learning}
& \xmark
& 95.05 & 34.86 & 27.54
& 93.67 & 34.29 & 14.99 \\

\rowcolor{oursrow}
\textbf{LIDO + RFA}
& \cmark
& 98.70 & 4.53 & 33.81
& 95.84 & 22.87 & 16.07 \\
\midrule
NDP~\citep{li2026neural}
& \cmark
& \textbf{99.53} & 1.43 & 74.24
& 99.26 & 3.30 & \textbf{61.31} \\

\rowcolor{oursrow}
\textbf{NDP + RFA}
& \cmark
& 99.46 & \textbf{0.98} & \textbf{76.41}
& \textbf{99.30} & \textbf{1.85} & 58.70 \\
\bottomrule
\end{tabular}
\vspace{-2mm}
\end{table*}

\begin{table*}[t]
\centering
\caption{
\textbf{Point-level anomaly segmentation performance on SemanticKITTI-OOD under the Single and Multi settings.}
All metrics are reported in percent.
Bold indicates the best reported result in each column.
Prior baseline numbers follow~\citep{mosco2026learning}; RFA models are adapted on STU-inlier scans and evaluated directly without re-adaptation.
}
\label{tab:semantickitti_ood}
\setlength{\tabcolsep}{8pt}
\renewcommand{\arraystretch}{1.10}
\small
\begin{tabular}{@{}lcccccc@{}}
\toprule
& \multicolumn{3}{c}{Single}
& \multicolumn{3}{c}{Multi} \\
\cmidrule(lr){2-4}
\cmidrule(lr){5-7}
Method
& AUROC $\uparrow$
& FPR@95 $\downarrow$
& AP $\uparrow$
& AUROC $\uparrow$
& FPR@95 $\downarrow$
& AP $\uparrow$ \\
\midrule
RbA~\citep{nayal2023rba}
& 59.68 & 100.00 & 4.56
& 71.39 & 100.00 & 13.63 \\

Max Logit~\citep{hendrycks2022scaling}
& 76.49 & 99.63 & 4.84
& 84.05 & 99.32 & 13.84 \\

Deep Ensemble~\citep{lakshminarayanan2017simple}
& 92.87 & 27.69 & 6.20
& 92.19 & 28.64 & 12.04 \\
\midrule
LIDO~\citep{mosco2026learning}
& 93.36 & 31.19 & 10.60
& 89.89 & 39.04 & 9.42 \\

\rowcolor{oursrow}
\textbf{LIDO + RFA}
& 96.86 & 13.61 & 14.25
& 94.26 & 21.81 & 11.13 \\
\midrule
NDP~\citep{li2026neural}
& 98.72 & 4.46 & 19.52
& 98.27 & 6.27 & 28.77 \\

\rowcolor{oursrow}
\textbf{NDP + RFA}
& \textbf{98.80} & \textbf{3.46} & \textbf{29.00}
& \textbf{98.50} & \textbf{3.18} & \textbf{36.22} \\
\bottomrule
\end{tabular}
\end{table*}

\subsection{Experimental Setup}
\label{sec:exp_setup}

\noindent\textbf{Baseline Detectors.}
We evaluate RFA with two pretrained LiDAR OOD baselines
(both pretrained on SemanticKITTI~\citep{behley2019semantickitti}):
LIDO~\citep{mosco2026learning}, which models inlier feature
distributions without auxiliary OOD samples, and
NDP~\citep{li2026neural}, which uses synthetic outlier exposure.
For NDP, we use its Extended Energy variant (NDP-EE).
For each baseline, we compare its original checkpoint with the
same checkpoint augmented by RFA to assess OOD improvement and
ID semantic preservation. Both RFA variants use Debiased OE during
adaptation.

\noindent\textbf{Datasets and Protocol.}
STU~\citep{nekrasov2025spotting} is a real-world LiDAR anomaly
segmentation benchmark with 19 validation and 51 test sequences,
plus two anomaly-free STU-inlier sequences.
We use 274 normal scans from sequences 201 and 206 for Debiased OE
adaptation: sequence 201 for training and a fixed Debiased OE set
from sequence 206 for checkpoint selection and threshold calibration.
Real evaluation OOD annotations and statistics are excluded from
these stages.
Evaluation follows the official STU protocol, excluding
out-of-range points and ignored labels.
To assess generalization beyond the STU adaptation domain, we
directly evaluate the STU-adapted checkpoints on SemanticKITTI-OOD
(Single/Multi)~\citep{mosco2026learning}, which inserts synthetic
anomalies into real scans.

\noindent\textbf{Metrics.}
We evaluate point-level anomaly segmentation using Average
Precision (AP), False Positive Rate at 95\% OOD recall (FPR@95),
and Area Under the ROC Curve (AUROC).
Higher AP and AUROC and lower FPR@95 are better.
For semantic segmentation, we track mean Intersection over Union
change ($\Delta\mathrm{mIoU}$) over known classes relative to the
frozen baseline.

\noindent\textbf{Implementation Details.}
We use $0.05$\,m voxelization and train for 25 epochs, sampling up to 1,024 ID and 512 synthetic OOD voxels per scan.
For NDP, we use AdamW (learning rate $7.5\times10^{-5}$, weight decay
$10^{-4}$); LIDO uses Adam (learning rate $10^{-3}$).
The Context Adapter comprises a $1\times1\times1$ pointwise branch and three
$3\times3\times3$ dilated sparse convolutions with dilations
$\{1,2,4\}$ (32 channels each), followed by a zero-initialized
$1\times1\times1$ projection ($K=4$ for NDP; adding a per-scan
mean-pooled global branch gives $K=5$ for LIDO).
We set the ID consistency weight to $1.0$, $\lambda_{\mathrm{ood}}=0.05$,
and $\lambda_{\mathrm{res}}=0.01$.
In NDP~\citep{li2026neural}, the Context Adapter takes 96-dimensional backbone features
to adapt the 128-dimensional point-head features before Extended Energy
scoring; in LIDO~\citep{mosco2026learning}, it takes 128-dimensional
skip features to adapt the 96-dimensional decoder features before
MAV-similarity and contrastive scoring.

\subsection{Main Results}
\label{sec:main_results}

\begin{table*}[t]
    \centering
    \caption{
        \textbf{Adaptation strategy and synthetic supervision on STU validation.}
        The spatial independent head, spatial score residual, and Context Adapter
        use the same frozen input features and spatial encoder
        architecture, with independently trained weights.
    }
    \label{tab:adaptation_supervision}
    \setlength{\tabcolsep}{7pt}
    \renewcommand{\arraystretch}{1.08}
    \small
    \begin{tabular}{@{}llcccc@{}}
        \toprule
        Adaptation
        & Supervision
        & AUROC$\uparrow$
        & FPR@95$\downarrow$
        & AP$\uparrow$
        & $\Delta$mIoU \\
        \midrule
        Frozen NDP
        & --
        & \textbf{99.53}
        & 1.43
        & 74.24
        & 0.00 \\
        \midrule
        Shared FT
        & Geometry-only OE
        & 99.40
        & 1.32
        & 74.91
        & $-0.70$ \\
        Shared FT
        & Debiased OE
        & 99.42
        & 1.18
        & 75.62
        & $-0.64$ \\
        OOD head FT
        & Debiased OE
        & 99.41
        & 1.22
        & 75.26
        & 0.00 \\
        Spatial independent head
        & Debiased OE
        & 99.45
        & 1.05
        & 76.08
        & 0.00 \\
        Spatial score residual
        & Debiased OE
        & 99.44
        & 1.08
        & 75.92
        & 0.00 \\
        \midrule
        Context Adapter
        & Geometry-only OE
        & 99.44
        & 1.11
        & 75.10
        & 0.00 \\
        \rowcolor{oursrow}
        \textbf{Context Adapter}
        & \textbf{Debiased OE}
        & 99.46
        & \textbf{0.98}
        & \textbf{76.41}
        & 0.00 \\
        \bottomrule
    \end{tabular}
\end{table*}

\noindent\textbf{Results on STU.}
Table~\ref{tab:stu_main} shows that RFA substantially improves
false-positive control even on the strong NDP baseline.
NDP + RFA achieves the lowest FPR@95 among all compared methods
on both validation and test sets, reducing it from 1.43\% to
0.98\% (31.5\% relative reduction) and from 3.30\% to 1.85\%
(43.9\% relative reduction), respectively.
RFA also markedly improves LIDO, lowering FPR@95 from 34.86\% to
4.53\% on validation and from 34.29\% to 22.87\% on test, with
concurrent gains in AUROC and AP.
Thus, the benefit is not limited to inlier-only detectors: RFA
further enhances NDP despite its existing synthetic OE training.

For NDP, the reduction in FPR@95 does not translate into a
uniform gain across the entire precision--recall curve:
validation AP rises from 74.24\% to 76.41\%, whereas test AP
decreases from 61.31\% to 58.70\%.
This reflects a tail trade-off consistent with
Table~\ref{tab:RFA_operating_points}: strongly suppressing false
alarms on complex normal structures yields substantially lower
FPR@95, while slightly dampening responses on rare real anomalies
whose geometry departs from deformed road surfaces.
Qualitatively, Figure~\ref{fig:stu_qualitative} illustrates that
NDP + RFA suppresses spurious anomaly responses on surrounding
ID structures compared to NDP.

\noindent\textbf{Results on SemanticKITTI-OOD.}
On SemanticKITTI-OOD, RFA improves all three metrics for both
baselines across the Single and Multi settings
(Table~\ref{tab:semantickitti_ood}).
Unlike the mixed AP results on STU, NDP + RFA achieves large AP
gains here---increasing by 9.48 and 7.45 percentage points under
Single and Multi, respectively---while reducing FPR@95 from
4.46\% to 3.46\% and from 6.27\% to 3.18\%, attaining the best
overall performance in both settings.
LIDO + RFA likewise reduces FPR@95 from 31.19\% to 13.61\%
(Single) and from 39.04\% to 21.81\% (Multi) with higher AUROC
and AP.
Together, these results confirm that RFA generalizes across
benchmarks and distinct scoring paradigms while strictly
preserving semantic predictions.

\begin{table*}[t]
    \centering
    \small
    \renewcommand{\arraystretch}{1.03}
    \caption{\textbf{Component ablations on STU validation (\%).}
    (a) With the Context Adapter fixed, Range enables range-aware placement and
    scaling; Intensity enables intensity resampling. Disabling
    both yields Geometry-only OE.
    (b) With Debiased OE fixed, Pointwise removes neighborhood
    aggregation and Single-context retains one context branch.
    All variants use zero initialization unless noted.}
    \label{tab:component_ablation}

    \begin{minipage}[t]{0.46\textwidth}
        \centering
        \textbf{(a) Debiased OE supervision}\par
        \vspace{2pt}
        \setlength{\tabcolsep}{4pt}
        \begin{tabular}{@{}ccrrr@{}}
            \toprule
            Range & Intensity & AUROC$\uparrow$
                  & FPR@95$\downarrow$ & AP$\uparrow$ \\
            \midrule
            \xmark & \xmark & 99.44 & 1.11 & 75.10 \\
            \cmark & \xmark & 99.45 & 1.04 & 75.72 \\
            \xmark & \cmark & 99.43 & 1.07 & 75.61 \\
            \rowcolor{oursrow}
            \cmark & \cmark & \textbf{99.46}
                   & \textbf{0.98} & \textbf{76.41} \\
            \bottomrule
        \end{tabular}
    \end{minipage}
    \hfill
    \begin{minipage}[t]{0.52\textwidth}
        \centering
        \textbf{(b) Context Adapter architecture}\par
        \vspace{2pt}
        \setlength{\tabcolsep}{4pt}
        \begin{tabular}{@{}lrrr@{}}
            \toprule
            Variant & AUROC$\uparrow$ & FPR@95$\downarrow$
                    & AP$\uparrow$ \\
            \midrule
            Pointwise            & 99.39 & 1.22 & 74.88 \\
            Single-context       & 99.42 & 1.13 & 75.41 \\
            Full, no zero init.  & 99.44 & 1.06 & 75.89 \\
            \rowcolor{oursrow}
            Full Context Adapter & \textbf{99.46} & \textbf{0.98}
                                 & \textbf{76.41} \\
            \bottomrule
        \end{tabular}
    \end{minipage}
    \vspace{-2mm}
\end{table*}

\subsection{Ablation Studies}
\label{sec:ablation}

To verify that RFA's gains arise from scorer-constrained feature
residuals, multi-scale geometric context, and debiased synthetic
supervision rather than extra capacity or generic fine-tuning, we
systematically isolate each design choice.
We conduct all ablations on the STU validation set using NDP-EE
as the baseline, examining adaptation interfaces, Context Adapter
design, Debiased OE supervision, distance stratification, training
objectives, and recall operating points.

\noindent\textbf{Adaptation Strategy and Adapter Design.}
Table~\ref{tab:adaptation_supervision} compares adaptation
interfaces under matched STU-inlier supervision.
Shared fine-tuning (Shared FT) lowers FPR@95 from 1.43\% to
1.18\% but degrades semantic mIoU by 0.64 points because updating
shared features alters inputs to the semantic head.
Among frozen-backbone variants ($\Delta\mathrm{mIoU}=0.00$),
fine-tuning the original OOD head (OOD head FT) yields 1.22\%
FPR@95, whereas the Context Adapter reaches 0.98\% FPR@95 and
76.41\% AP, outperforming both the spatial independent head
(1.05\% FPR@95) and spatial score residual (1.08\% FPR@95)
despite identical spatial encoders.
This supports our scorer-constrained principle: correcting
features before the frozen scorer preserves its discriminative
structure more effectively than fine-tuning the scorer or
learning a separate scoring rule.

Table~\ref{tab:component_ablation}(b) ablates spatial context and
initialization in the Context Adapter.
FPR@95 drops from 1.22\% (Pointwise) to 1.13\% (Single-context)
and 0.98\% (Full Context Adapter), confirming that multi-scale 3D
context mitigates sensing-induced geometric incompleteness.
Removing zero initialization degrades FPR@95 to 1.06\%,
highlighting the benefit of anchoring adaptation to the
pretrained response.

\begin{figure}[t]
    \centering
    \includegraphics[width=\linewidth]{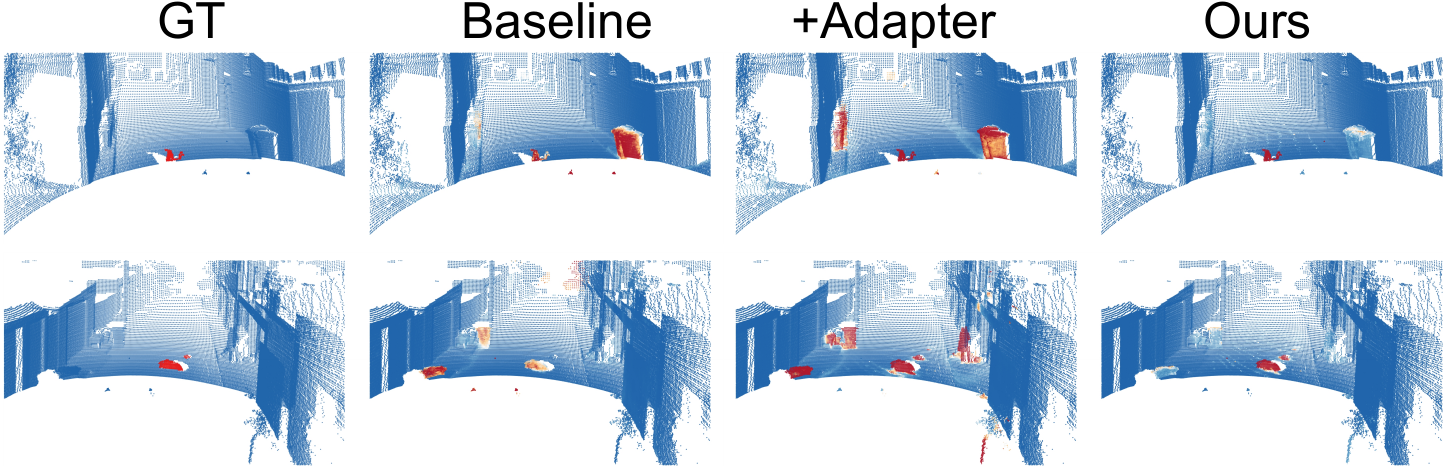}
\caption{\textbf{Qualitative ablation on STU validation.}
Left to right: OOD ground truth (GT), frozen NDP (Baseline),
Context Adapter with Geometry-only OE (+Adapter), and with
Debiased OE (Ours).}
    \label{fig:ablation_visualization}
\end{figure}

\noindent\textbf{Synthetic Supervision.}
Holding the Context Adapter and sampling budgets fixed,
Table~\ref{tab:component_ablation}(a) isolates Debiased OE's
components beyond Geometry-only OE: adding range-aware placement
and scaling or intensity resampling individually improves both
FPR@95 and AP, and combining both achieves the best overall
performance ($0.98\%$ FPR@95, $76.41\%$ AP), confirming that
mitigating spatial and reflectance shortcuts is complementary
(Figure~\ref{fig:ablation_visualization}).

\noindent\textbf{Training Objective and Distance Stratification.}
Table~\ref{tab:stratified_and_loss}(b) removes one objective term at a time
with the Context Adapter and Debiased OE fixed. Removing
$\mathcal{L}_{\mathrm{ID}}$ causes the largest FPR@95 degradation
($0.98\%$ to $1.21\%$), confirming its role in preventing score drift on
normal structures, while removing $\mathcal{L}_{\mathrm{res}}$ degrades
both FPR@95 and AP, validating residual magnitude regularization across
the full voxel support.
Table~\ref{tab:stratified_and_loss}(a) further stratifies performance by
horizontal sensor distance: RFA delivers monotonically larger gains in
sparser regimes, reaching $+4.81$ AP and a $35.9\%$ relative FPR@95
reduction at $d \ge 40$\,m.

\begin{table}[t]
    \centering
    \footnotesize
    \setlength{\tabcolsep}{2pt}
    \renewcommand{\arraystretch}{0.96}
    \setlength{\aboverulesep}{1.5pt}
    \setlength{\belowrulesep}{1.5pt}
    \caption{\textbf{Distance-stratified evaluation and training objective ablation on STU validation (\%).}}
    \label{tab:stratified_and_loss}
    \vspace{-2pt}
    \begin{tabular*}{\linewidth}{@{\extracolsep{\fill}}lcccc@{}}
        \toprule
        \multicolumn{5}{@{}l}{\emph{(a) Stratified by horizontal sensor distance}} \\
        \midrule
        & \multicolumn{2}{c}{NDP}
        & \multicolumn{2}{c}{NDP + RFA} \\
        \cmidrule(lr){2-3}
        \cmidrule(l){4-5}
        Distance & FPR@95$\downarrow$ & AP$\uparrow$ & FPR@95$\downarrow$ & AP$\uparrow$ \\
        \midrule
        $d < 20$\,m        & 0.86 & 82.60 & \textbf{0.70} & \textbf{83.42} \\
        $20 \le d < 40$\,m & 1.47 & 72.84 & \textbf{1.03} & \textbf{75.06} \\
        $d \ge 40$\,m      & 2.31 & 58.91 & \textbf{1.48} & \textbf{63.72} \\
        \bottomrule
    \end{tabular*}
    \vspace{4pt}
    \begin{tabular*}{\linewidth}{@{\extracolsep{\fill}}lrrr@{}}
        \toprule
        \multicolumn{4}{@{}l}{\emph{(b) Training objective ablation}} \\
        \midrule
        Configuration & AUROC$\uparrow$ & FPR@95$\downarrow$ & AP$\uparrow$ \\
        \midrule
        w/o $\mathcal{L}_{\mathrm{ID}}$  & 99.40 & 1.21 & 76.08 \\
        w/o $\mathcal{L}_{\mathrm{res}}$ & 99.45 & 1.09 & 76.02 \\
        \rowcolor{oursrow}
        Full objective & \textbf{99.46} & \textbf{0.98} & \textbf{76.41} \\
        \bottomrule
    \end{tabular*}
    \vspace{-5mm}
\end{table}

\noindent\textbf{Operating Points.}
Table~\ref{tab:RFA_operating_points} evaluates RFA across recall
levels and under a fixed deployment threshold calibrated on
synthetic data.
RFA lowers FPR at 90\%, 95\%, and 97\% recall, whereas reaching
99\% recall admits more false positives than frozen NDP (10.50\%
vs.\ 6.85\%).
Under the fixed threshold on real scans, RFA reduces FPR from
1.28\% to 0.84\% with a slight recall decrease (93.80\% to
92.90\%), reflecting a trade-off between fewer false alarms and
marginal recall reduction.

\begin{table}[t]
    \centering
    \small
    \setlength{\tabcolsep}{5pt}
    \renewcommand{\arraystretch}{1.03}
    \caption{\textbf{OOD operating points on STU validation (\%).}}
    \label{tab:RFA_operating_points}
    \begin{tabular}{@{}lrr@{}}
        \toprule
        Metric & Frozen NDP & NDP + RFA \\
        \midrule
        FPR at 90\% recall$\downarrow$ & 0.48 & \textbf{0.41} \\
        FPR at 95\% recall$\downarrow$ & 1.43 & \textbf{0.98} \\
        FPR at 97\% recall$\downarrow$ & 2.81 & \textbf{2.19} \\
        FPR at 99\% recall$\downarrow$ & \textbf{6.85} & 10.50 \\
        \midrule
        Fixed-threshold recall$\uparrow$ & \textbf{93.80} & 92.90 \\
        Fixed-threshold FPR$\downarrow$  & 1.28 & \textbf{0.84} \\
        \bottomrule
    \end{tabular}
\end{table}

\begin{table}[t]
\centering
\caption{\textbf{Inference efficiency on STU. }}
\label{tab:efficiency}
\vspace{-2pt}
\setlength{\tabcolsep}{3.5pt}
\renewcommand{\arraystretch}{0.95}
\setlength{\aboverulesep}{1.5pt}
\setlength{\belowrulesep}{1.5pt}
\footnotesize
\begin{tabular}{@{}lccc@{}}
\toprule
Method & Params (M) & Runtime (ms) & Memory (GB) \\
\midrule
LIDO & 21.73 & 29.85 & 0.53 \\
\rowcolor{oursrow}
\textbf{LIDO + RFA} & 22.08 & 30.31 & 1.17 \\
\midrule
NDP & 39.70 & 49.95 & 0.69 \\
\rowcolor{oursrow}
\textbf{NDP + RFA} & 39.97 & 68.62 & 0.77 \\
\bottomrule
\end{tabular}
\vspace{-4mm}
\end{table}

\subsection{Efficiency Analysis}
Table~\ref{tab:efficiency} summarizes single-scan inference efficiency on STU.
RFA adds only $0.27$--$0.35$\,M trainable parameters while keeping both LIDO + RFA
($30.31$\,ms) and NDP + RFA ($68.62$\,ms) well within the $100$\,ms budget of
$10$\,Hz LiDAR sensors. The latency and peak-memory increases arise from runtime
neighborhood lookups and intermediate activation buffers in the Context Adapter's
parallel dilated sparse convolutions, varying across baselines due to their distinct
sparse backends and active voxel densities at the injection stage.

\section{Conclusion}
\label{sec:conclusion}

In this papaer, we introduced Residual Feature Adaptation (RFA), a lightweight,
scorer-constrained framework that enhances pretrained 3D LiDAR OOD
detectors while strictly preserving semantic predictions. By freezing the backbone, semantic head,
and OOD scorer, RFA pairs a Context Adapter with Debiased OE using only
0.27--0.35\,M trainable parameters, achieving state-of-the-art FPR@95
on STU and consistent cross-benchmark gains on SemanticKITTI-OOD.
Extensive ablation analyses confirm that zero-initialized feature
residuals outperform alternative adaptation interfaces, deliver the
largest gains in sparse long-range regions, and retain real-time
feasibility for 10\,Hz LiDAR sensors.

\clearpage

\section*{Impact Statement}
This paper advances Machine Learning for 3D LiDAR out-of-distribution detection, supporting safer autonomous driving perception without degrading semantic segmentation. Because adaptation relies on synthetic outliers, safety-critical deployment still requires thorough real-world validation.

\section*{LLM Usage Statement}
Generative AI was used solely for language polishing and drafting the schematic illustration (Figure~\ref{fig:motivation}). All research, methods, and experiments are the authors' own, and all AI-assisted content was manually verified.
\bibliography{example_paper}
\bibliographystyle{icml2027}

\newpage
\appendix
\onecolumn 

\counterwithin{figure}{section}
\counterwithin{table}{section}
\counterwithin{equation}{section}

This appendix is organized as follows: Appendix~\ref{app:method}
details Debiased OE parameterization, detector-specific objectives, and
experimental protocols; Appendix~\ref{app:metrics} defines the
evaluation metrics; Appendix~\ref{app:ablations} presents stratified,
per-sequence, sensitivity, and semantic preservation analyses;
Appendix~\ref{app:qualitative} shows additional qualitative results;
and Appendix~\ref{app:limitations} discusses limitations.

\section{Additional Method and Implementation Details}
\label{app:method}

\subsection{Debiased OE Parameterization}
\label{app:lsoe}

Debiased OE operates exclusively on valid road points (semantic class~40),
with horizontal sensor distance $r=\|(x,y)\|_2$.
Patch center $\mathbf{c}$ is sampled over road points with normalized
piecewise weights $w(r)=3$ for $r\in[5,30]\,\mathrm{m}$ and $w(r)=1$
otherwise.
Base radius $\rho_0\sim\mathcal{U}(0.75,1.50)\,\mathrm{m}$ and base
height $s_0\sim\mathcal{U}(0.25,1.00)\,\mathrm{m}$ are scaled by
distance:
\begin{align}
    \rho(r) &= \rho_0 \cdot
    \operatorname{clip}\!\left(\sqrt{\max(r,5)/15},\,0.80,\,1.50\right), \\
    a(r) &= s_0 \cdot
    \operatorname{clip}\!\left((\max(r,5)/15)^{0.25},\,0.85,\,1.25\right).
\end{align}
Candidate points $\mathcal{Q}$ are retrieved via a radius ball query
of radius $\rho(r)$ (discarded if $|\mathcal{Q}|<5$).
We evaluate a $192\times192$ fBm Perlin field~\citep{perlin1985an}
(3 octaves, $3\times3$ base grid, persistence $0.55$, lacunarity $2$),
min--max normalized to $[0,1]$, retain points above quantile $q=0.70$,
linearly rescale their responses to $g_i\in[0,1]$, and lift them by
$\Delta z_i = g_i a(r)$ (dropping points with $\Delta z_i<0.01\,\mathrm{m}$).
The local graph $\mathcal{G}_{\mathrm{patch}}$ is formed via DBSCAN
($\varepsilon=0.1\,\mathrm{m}$, \texttt{min\_samples=1}) to retain the
largest connected component $\mathcal{R}$.
For each $i\in\mathcal{R}$, reflectance intensity is resampled as
$\widetilde{I}_i=\operatorname{clip}(u_i,0.030,1.800)$ with
$u_i\sim\operatorname{LogNormal}(-1.56,\,0.65^2)$.

\subsection{Detector-Specific Training Objectives}
\label{app:losses}

Let $\mathbf{z}_v^0$ and $\mathbf{z}_v^1$ denote pre-scoring logits
from $\mathbf{F}_0$ and $\mathbf{F}_1=\mathbf{F}_0+\Delta\mathbf{F}$,
and $\operatorname{sg}(\cdot)$ denote stop-gradient.

\noindent\textbf{NDP.}
ID consistency combines pseudo-label cross-entropy and squared
Shannon-entropy matching on $\mathcal{V}_{\mathrm{ID}}$:
\begin{equation}
    \mathcal{L}_{\mathrm{cls}}
    = \left\langle
        \operatorname{CE}\!\left(\mathbf{z}_v^1,\,\arg\max_c z_{v,c}^0\right)
      \right\rangle_{\mathcal{V}_{\mathrm{ID}}},
    \quad
    \mathcal{L}_{\mathrm{ent}}
    = \left\langle
        \left(H(\mathbf{z}_v^1)-\operatorname{sg}(H(\mathbf{z}_v^0))\right)^2
      \right\rangle_{\mathcal{V}_{\mathrm{ID}}},
\end{equation}
where $H(\mathbf{z})=-\sum_c p_c\log p_c$ and
$\mathbf{p}=\operatorname{softmax}(\mathbf{z})$.
Together with Eq.~\eqref{eq:loss_ood} and Eq.~\eqref{eq:loss_res}
($C=128$), the full objective is
$\mathcal{L}^{\mathrm{NDP}}=\mathcal{L}_{\mathrm{cls}}+\mathcal{L}_{\mathrm{ent}}+0.05\,\mathcal{L}_{\mathrm{OOD}}+0.01\,\mathcal{L}_{\mathrm{res}}$.

\noindent\textbf{LIDO.}
Unnormalized anomaly scores combine MAV-similarity and contrastive
branches:
\begin{equation}
    s_v = \frac{\left(1-\max_c\cos(\mathbf{h}_v,\boldsymbol{\mu}_c)\right)\widetilde{H}(\mathbf{z}_v)
    + \left[1-\|\mathbf{c}_v\|_2/5\right]_+}{2},
\end{equation}
where $\mathbf{h}_v$ is the MAV-branch feature, $\boldsymbol{\mu}_c$
are frozen class prototypes,
$\widetilde{H}(\mathbf{z}_v)=H(\mathbf{z}_v)/\log|\mathcal{C}_{\mathrm{ID}}|$,
and $\mathbf{c}_v$ is the contrastive embedding.
Using normalized entropy in $\mathcal{L}_{\mathrm{ent}}$ and $C=96$
in $\mathcal{L}_{\mathrm{res}}$, LIDO adds SmoothL1~\citep{girshick2015fast}
($\beta=1$) score anchoring against detached baseline scores $s_v^0$:
\begin{equation}
    \mathcal{L}_{\mathrm{score}}^{\mathrm{LIDO}}
    = \left\langle\operatorname{SmoothL1}\!\left(s_v^1,\operatorname{sg}(s_v^0)\right)\right\rangle_{\mathcal{V}_{\mathrm{ID}}}
    + \left\langle\operatorname{SmoothL1}\!\left(s_v^1,\operatorname{sg}(s_v^0)\right)\right\rangle_{\mathcal{V}_{\mathrm{OOD}}},
\end{equation}
giving $\mathcal{L}^{\mathrm{LIDO}}=\mathcal{L}_{\mathrm{cls}}+\mathcal{L}_{\mathrm{ent}}+\mathcal{L}_{\mathrm{score}}^{\mathrm{LIDO}}+0.05\,\mathcal{L}_{\mathrm{OOD}}+0.01\,\mathcal{L}_{\mathrm{res}}$.

\subsection{Implementation, Calibration, and Baseline Details}
\label{app:protocols}

\noindent\textbf{Implementation and Runtime.}
Each Context Adapter branch applies ReLU without normalization.
Timings in Table~\ref{tab:efficiency} measure GPU forward latency
from voxelized input to anomaly scores under \texttt{inference\_mode}
across all 1,960 STU validation scans on a single NVIDIA RTX~4090 GPU
(averaged over 3 passes after 50 warm-up iterations).

\noindent\textbf{Selection and Calibration.}
Checkpoints are saved every 2 epochs and selected on the fixed
sequence-206 Debiased OE set by minimizing FPR@95 among models whose
synthetic AP stays within $0.5$ percentage points of epoch~0
(falling back to highest AP if none qualifies).
The fixed deployment threshold $\tau$ in
Table~\ref{tab:RFA_operating_points} is calibrated on the same
sequence-206 set as the highest score achieving $\ge 95\%$ TPR.

\noindent\textbf{Table~\ref{tab:adaptation_supervision} Baselines.}
All interface variants train on sequence~201 under matched sampling
budgets: \emph{Shared FT} unfreezes shared decoder features with a
frozen semantic head; \emph{OOD head FT} fine-tunes the pretrained
OOD head atop a frozen backbone; \emph{Spatial independent head} and
\emph{Spatial score residual} share the Context Adapter's sparse spatial
encoder but output a standalone score or an additive scalar score
residual instead of a feature residual.

\section{Evaluation Metrics}
\label{app:metrics}

Following the official evaluation protocols~\citep{nekrasov2025spotting,mosco2026learning},
each point inherits the continuous anomaly score $s_i \in \mathbb{R}$ of
its assigned voxel, and all valid points across the evaluation split
(excluding out-of-range points and ignored labels) are pooled into a
single evaluation set $\mathcal{P}_{\mathrm{eval}}$.
Let $y_i \in \{0,1\}$ denote the binary ground-truth label ($y_i=1$ for
OOD and $y_i=0$ for ID), with
$N_+ = \sum_{i\in\mathcal{P}_{\mathrm{eval}}}\mathbb{I}(y_i=1)$ OOD
points and $N_- = \sum_{i\in\mathcal{P}_{\mathrm{eval}}}\mathbb{I}(y_i=0)$
ID points.

For any detection threshold $\tau \in \mathbb{R}$, the true-positive and
false-positive counts are
\begin{equation}
    \mathrm{TP}(\tau) = \sum_{i\in\mathcal{P}_{\mathrm{eval}}}\mathbb{I}(s_i \ge \tau \land y_i = 1),
    \qquad
    \mathrm{FP}(\tau) = \sum_{i\in\mathcal{P}_{\mathrm{eval}}}\mathbb{I}(s_i \ge \tau \land y_i = 0),
\end{equation}
which define the true-positive rate (recall), false-positive rate, and
precision at threshold $\tau$:
\begin{equation}
    \mathrm{TPR}(\tau) = \frac{\mathrm{TP}(\tau)}{N_+},
    \qquad
    \mathrm{FPR}(\tau) = \frac{\mathrm{FP}(\tau)}{N_-},
    \qquad
    \mathrm{Prec}(\tau) = \frac{\mathrm{TP}(\tau)}{\mathrm{TP}(\tau) + \mathrm{FP}(\tau)}.
\end{equation}
All metrics below are reported in percent:

\noindent\textbf{AUROC ($\uparrow$).}
The Area Under the Receiver Operating Characteristic curve measures
threshold-independent separability between ID and OOD points by
integrating $\mathrm{TPR}(\tau)$ against $\mathrm{FPR}(\tau)$ as $\tau$
sweeps from $+\infty$ to $-\infty$:
\begin{equation}
    \mathrm{AUROC} = \int_0^1 \mathrm{TPR}\!\left(\mathrm{FPR}^{-1}(u)\right)\mathrm{d}u.
\end{equation}

\noindent\textbf{FPR@95 ($\downarrow$).}
The False Positive Rate at 95\% OOD recall evaluates false-alarm
suppression at a high-recall operating point:
\begin{equation}
    \mathrm{FPR@95} = \mathrm{FPR}(\tau_{95}),
    \qquad
    \tau_{95} = \sup\left\{\tau \in \mathbb{R} : \mathrm{TPR}(\tau) \ge 0.95\right\}.
\end{equation}

\noindent\textbf{AP ($\uparrow$).}
Average Precision summarizes the precision--recall trade-off under
severe class imbalance ($N_+ \ll N_-$). Let
$\tau_1 > \tau_2 > \dots > \tau_M$ be all distinct score thresholds in
descending order (with $\mathrm{TPR}(\tau_0)=0$); then
\begin{equation}
    \mathrm{AP} = \sum_{k=1}^{M} \bigl(\mathrm{TPR}(\tau_k) - \mathrm{TPR}(\tau_{k-1})\bigr)\,\mathrm{Prec}(\tau_k).
\end{equation}

\noindent\textbf{Semantic Segmentation mIoU ($\uparrow$).}
Over known classes $\mathcal{C}_{\mathrm{ID}}$, per-class IoU and
overall mIoU are defined as
\begin{equation}
    \mathrm{IoU}_c = \frac{\mathrm{TP}_c}{\mathrm{TP}_c + \mathrm{FP}_c + \mathrm{FN}_c},
    \qquad
    \mathrm{mIoU} = \frac{1}{|\mathcal{C}_{\mathrm{ID}}|}\sum_{c\in\mathcal{C}_{\mathrm{ID}}}\mathrm{IoU}_c,
\end{equation}
and $\Delta\mathrm{mIoU} = \mathrm{mIoU}_{\mathrm{adapt}} - \mathrm{mIoU}_{\mathrm{base}}$
measures semantic change relative to the frozen baseline.

\section{Extended Analyses and Ablations}
\label{app:ablations}

\subsection{Point-Count-Stratified Evaluation}
\label{app:stratified}

Complementing the sensor-distance stratification in
Table~\ref{tab:stratified_and_loss}(a), Table~\ref{tab:stratified_analysis}
stratifies STU validation performance of NDP and NDP + RFA by the number of
LiDAR points per anomaly instance.
RFA achieves its largest gains on sparse instances ($\le 20$ points),
improving AP by $+5.38$ points ($52.43\%$ to $57.81\%$) and reducing FPR@95
from $2.56\%$ to $1.63\%$ ($36.3\%$ relative reduction), further confirming
that multi-scale geometric context mitigates sensing-induced geometric
incompleteness when point density is low.

\begin{table}[t]
    \centering
    \small
    \setlength{\tabcolsep}{5pt}
    \renewcommand{\arraystretch}{1.05}
    \caption{\textbf{Point-count-stratified anomaly detection on STU validation (\%).}}
    \label{tab:stratified_analysis}
    \begin{tabular}{@{}lcccc@{}}
        \toprule
        & \multicolumn{2}{c}{NDP}
        & \multicolumn{2}{c}{NDP + RFA} \\
        \cmidrule(lr){2-3}
        \cmidrule(l){4-5}
        Instance Points & FPR@95$\downarrow$ & AP$\uparrow$ & FPR@95$\downarrow$ & AP$\uparrow$ \\
        \midrule
        $\le 20$   & 2.56 & 52.43 & \textbf{1.63} & \textbf{57.81} \\
        $21$--$100$ & 1.61 & 68.73 & \textbf{1.11} & \textbf{71.46} \\
        $> 100$    & 0.82 & 84.08 & \textbf{0.69} & \textbf{84.96} \\
        \bottomrule
    \end{tabular}
\end{table}

\subsection{Per-Sequence Evaluation on STU}
\label{app:per_seq}

Because point-level pooled metrics can be dominated by longer sequences
or scenes with larger anomalies, we evaluate performance independently
on each of the 19 STU validation sequences for both NDP
(Table~\ref{tab:app_per_seq_ndp}) and LIDO
(Table~\ref{tab:app_per_seq_lido}).
For NDP, RFA lowers FPR@95 on 15 out of 19 sequences, reducing the
macro-mean FPR@95 from $1.90\%$ to $1.77\%$ and the median FPR@95 from
$0.45\%$ to $0.14\%$, while improving macro-mean AP from $73.79\%$ to
$75.78\%$ (median $79.66\%$ to $80.70\%$).
For LIDO, RFA lowers FPR@95 on 17 out of 19 sequences and raises AUROC
on 18 out of 19 sequences, reducing macro-mean FPR@95 from $33.07\%$ to
$6.11\%$ (median $18.88\%$ to $1.11\%$) and boosting macro-mean AUROC
from $90.95\%$ to $98.63\%$.
Although LIDO's unweighted macro-mean AP shifts from $30.22\%$ to
$26.65\%$ due to precision trade-offs on smaller sequences, substantial
AP gains on major anomaly sequences (e.g., Seq.~125 and Seq.~141, which
together contain over half of all validation OOD points) drive the
pooled AP improvement from $27.54\%$ to $33.81\%$.
Overall, these results confirm that RFA's improvements hold broadly
across diverse driving environments rather than being confined to a few
sequences.

\begin{table}[t]
\centering
\small
\caption{\textbf{Per-sequence anomaly segmentation performance for NDP on the STU validation set (\%).} Metrics are computed independently within each sequence, followed by the macro-average (Mean), Median, and point-pooled (All) results across all 19 sequences. Bold indicates the better result between Frozen NDP and NDP + RFA.}
\label{tab:app_per_seq_ndp}
\setlength{\tabcolsep}{5pt}
\begin{tabular}{@{}lccccccc@{}}
\toprule
& & \multicolumn{3}{c}{Frozen NDP} & \multicolumn{3}{c}{NDP + RFA (Ours)} \\
\cmidrule(lr){3-5} \cmidrule(l){6-8}
Seq.\ ID & Frames & AUROC$\uparrow$ & FPR@95$\downarrow$ & AP$\uparrow$ & AUROC$\uparrow$ & FPR@95$\downarrow$ & AP$\uparrow$ \\
\midrule
125 & 210 & \textbf{99.91} & \textbf{0.10} & \textbf{86.07} & 99.89 & 0.27 & 85.15 \\
137 & 46  & 99.73 & 1.09 & \textbf{75.98} & \textbf{99.92} & \textbf{0.20} & 75.45 \\
138 & 83  & \textbf{99.71} & 1.63 & 75.85 & 99.69 & \textbf{1.27} & \textbf{77.78} \\
139 & 99  & \textbf{99.88} & 0.45 & \textbf{80.47} & 99.87 & \textbf{0.17} & 77.70 \\
140 & 75  & \textbf{99.89} & \textbf{0.06} & \textbf{82.57} & \textbf{99.89} & \textbf{0.06} & 82.12 \\
141 & 307 & \textbf{98.60} & \textbf{11.95} & \textbf{66.22} & 98.14 & 17.38 & 63.66 \\
142 & 87  & 97.27 & 13.43 & 3.93 & \textbf{98.33} & \textbf{9.80} & \textbf{5.94} \\
143 & 91  & \textbf{99.67} & 1.60 & 58.07 & 99.58 & \textbf{1.57} & \textbf{66.60} \\
144 & 79  & 99.99 & 0.02 & 89.12 & \textbf{100.00} & \textbf{0.01} & \textbf{95.43} \\
145 & 92  & 99.94 & 0.07 & 88.25 & \textbf{99.98} & \textbf{0.02} & \textbf{92.64} \\
146 & 57  & 99.69 & 0.33 & 80.71 & \textbf{99.90} & \textbf{0.06} & \textbf{82.43} \\
147 & 111 & 99.77 & 0.77 & 79.66 & \textbf{99.80} & \textbf{0.13} & \textbf{81.66} \\
148 & 115 & \textbf{99.87} & \textbf{0.03} & 82.69 & \textbf{99.87} & 0.04 & \textbf{86.50} \\
149 & 102 & \textbf{99.81} & 1.23 & \textbf{81.09} & 99.77 & \textbf{0.77} & 80.70 \\
150 & 156 & \textbf{99.65} & 1.62 & 77.97 & 99.56 & \textbf{1.42} & \textbf{79.43} \\
151 & 51  & 99.97 & 0.02 & 79.83 & \textbf{99.99} & \textbf{0.01} & \textbf{84.52} \\
152 & 61  & 99.78 & 1.39 & \textbf{63.83} & \textbf{99.95} & \textbf{0.14} & 62.51 \\
153 & 75  & \textbf{99.87} & \textbf{0.06} & 77.75 & 99.83 & 0.09 & \textbf{82.77} \\
169 & 63  & 99.71 & 0.28 & 71.90 & \textbf{99.81} & \textbf{0.14} & \textbf{76.74} \\
\midrule
\textbf{Mean}   & --   & 99.62 & 1.90 & 73.79 & \textbf{99.67} & \textbf{1.77} & \textbf{75.78} \\
\textbf{Median} & --   & 99.78 & 0.45 & 79.66 & \textbf{99.87} & \textbf{0.14} & \textbf{80.70} \\
\rowcolor{oursrow}
\textbf{All (Pooled)} & 1960 & \textbf{99.53} & 1.43 & 74.24 & 99.46 & \textbf{0.98} & \textbf{76.41} \\
\bottomrule
\end{tabular}
\end{table}

\begin{table}[t]
\centering
\small
\caption{\textbf{Per-sequence anomaly segmentation performance for LIDO on the STU validation set (\%).} Metrics are computed independently within each sequence, followed by the macro-average (Mean), Median, and point-pooled (All) results across all 19 sequences. Bold indicates the better result between Frozen LIDO and LIDO + RFA.}
\label{tab:app_per_seq_lido}
\setlength{\tabcolsep}{5pt}
\begin{tabular}{@{}lccccccc@{}}
\toprule
& & \multicolumn{3}{c}{Frozen LIDO} & \multicolumn{3}{c}{LIDO + RFA (Ours)} \\
\cmidrule(lr){3-5} \cmidrule(l){6-8}
Seq.\ ID & Frames & AUROC$\uparrow$ & FPR@95$\downarrow$ & AP$\uparrow$ & AUROC$\uparrow$ & FPR@95$\downarrow$ & AP$\uparrow$ \\
\midrule
125 & 210 & 98.01 & 12.56 & 47.34 & \textbf{99.28} & \textbf{3.07} & \textbf{67.11} \\
137 & 46  & 63.62 & 89.52 & 1.15  & \textbf{97.49} & \textbf{13.02} & \textbf{2.31} \\
138 & 83  & 97.43 & 18.88 & 20.00 & \textbf{99.74} & \textbf{0.85} & \textbf{23.37} \\
139 & 99  & 98.60 & 4.37  & \textbf{18.11} & \textbf{99.64} & \textbf{1.02} & 13.67 \\
140 & 75  & 99.25 & 2.29  & \textbf{39.46} & \textbf{99.77} & \textbf{0.79} & 26.16 \\
141 & 307 & 97.02 & \textbf{14.95} & 12.37 & \textbf{97.45} & 16.66 & \textbf{22.78} \\
142 & 87  & 45.24 & 96.37 & 0.02  & \textbf{92.58} & \textbf{30.32} & \textbf{0.75} \\
143 & 91  & \textbf{98.10} & \textbf{6.84} & 4.97 & 98.02 & 8.55 & \textbf{5.29} \\
144 & 79  & 87.14 & 91.44 & \textbf{38.49} & \textbf{98.55} & \textbf{8.05} & 16.36 \\
145 & 92  & 90.91 & 51.68 & \textbf{27.40} & \textbf{99.49} & \textbf{1.11} & 15.93 \\
146 & 57  & 83.84 & 69.29 & \textbf{30.83} & \textbf{98.31} & \textbf{11.64} & 22.64 \\
147 & 111 & 98.41 & 4.44  & \textbf{53.23} & \textbf{99.86} & \textbf{0.56} & 50.02 \\
148 & 115 & 98.89 & 4.01  & \textbf{51.42} & \textbf{99.84} & \textbf{0.67} & 49.44 \\
149 & 102 & 96.28 & 28.48 & \textbf{35.70} & \textbf{99.66} & \textbf{0.87} & 32.46 \\
150 & 156 & 97.21 & 24.35 & \textbf{45.02} & \textbf{99.73} & \textbf{0.94} & 43.51 \\
151 & 51  & 97.87 & 17.14 & \textbf{64.10} & \textbf{99.85} & \textbf{0.65} & 63.71 \\
152 & 61  & 89.42 & 51.82 & \textbf{30.12} & \textbf{99.09} & \textbf{2.82} & 14.28 \\
153 & 75  & 98.83 & 4.50  & \textbf{49.98} & \textbf{99.70} & \textbf{0.84} & 29.95 \\
169 & 63  & 91.99 & 35.42 & 4.49  & \textbf{95.98} & \textbf{13.75} & \textbf{6.59} \\
\midrule
\textbf{Mean}   & --   & 90.95 & 33.07 & \textbf{30.22} & \textbf{98.63} & \textbf{6.11} & 26.65 \\
\textbf{Median} & --   & 97.21 & 18.88 & \textbf{30.83} & \textbf{99.49} & \textbf{1.11} & 22.78 \\
\rowcolor{oursrow}
\textbf{All (Pooled)} & 1960 & 95.05 & 34.86 & 27.54 & \textbf{98.70} & \textbf{4.53} & \textbf{33.81} \\
\bottomrule
\end{tabular}
\end{table}

\subsection{Debiased OE Hyperparameter Sensitivity}
\label{app:lsoe_sensitivity}

\begin{figure}[t]
    \centering
    \includegraphics[width=0.72\linewidth]{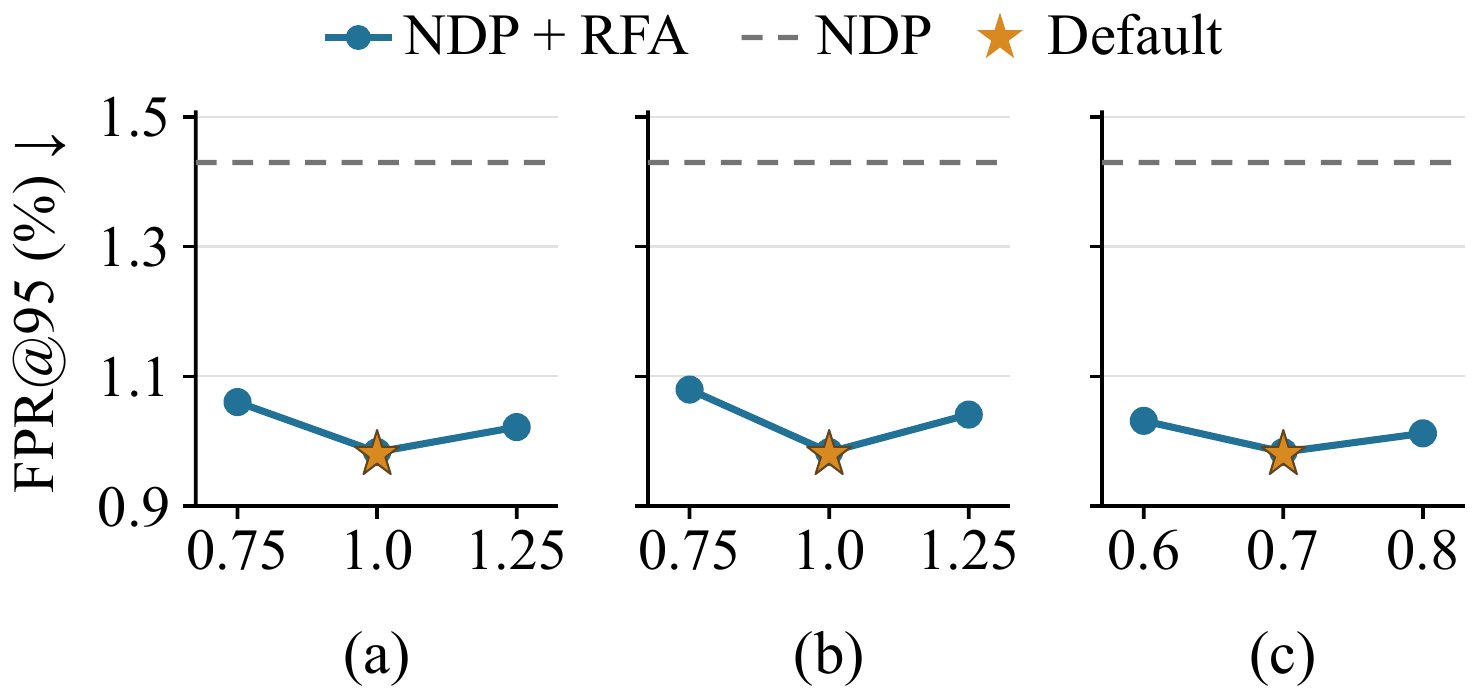}
    \caption{\textbf{Sensitivity to Debiased OE hyperparameters on STU validation.}
    FPR@95 ($\downarrow$) of NDP + RFA when varying
    (a)~patch radius multiplier $s_\rho$,
    (b)~vertical displacement multiplier $s_a$, and
    (c)~Perlin quantile threshold $q$.
    Orange stars mark the default setting ($s_\rho=1.0$, $s_a=1.0$,
    $q=0.7$), and the dashed line denotes frozen NDP ($1.43\%$).}
    \label{fig:app_lsoe_sensitivity}
\end{figure}

Figure~\ref{fig:app_lsoe_sensitivity} evaluates the sensitivity of
NDP + RFA on STU validation to single-parameter perturbations around
the default Debiased OE configuration (Appendix~\ref{app:lsoe}), varying
the patch radius multiplier $s_\rho \in \{0.75, 1.0, 1.25\}$, vertical
displacement multiplier $s_a \in \{0.75, 1.0, 1.25\}$, and Perlin
quantile threshold $q \in \{0.6, 0.7, 0.8\}$.
Across all tested settings, FPR@95 stays tightly bounded within
$0.98\%$--$1.08\%$, consistently outperforming frozen NDP ($1.43\%$)
and confirming that RFA does not rely on brittle hyperparameter tuning.

\subsection{Semantic Segmentation Preservation}
\label{app:semantic}

Because RFA freezes both the pretrained backbone and the semantic
classification head, semantic predictions remain strictly identical
before and after adaptation ($\Delta\mathrm{IoU}=0.00$ across every
known class).
Table~\ref{tab:app_lido_iou} reports the per-class IoU and overall
19-class mIoU of LIDO and LIDO + RFA on the STU validation set
(listing the 14 SemanticKITTI classes present with non-zero IoU).

\begin{table}[t]
    \centering
    \small
    \setlength{\tabcolsep}{3pt}
    \renewcommand{\arraystretch}{0.95}
    \caption{\textbf{Per-class semantic IoU (\%) on STU validation.}
    LIDO and LIDO + RFA achieve identical IoU for every class
    ($\Delta\mathrm{IoU}=0.00$).
    Overall mIoU is computed over all 19 SemanticKITTI classes.}
    \label{tab:app_lido_iou}
    \begin{tabular}{@{}lrr@{\hspace{9pt}}lrr@{}}
        \toprule
        Class & IoU & $\Delta$ & Class & IoU & $\Delta$ \\
        \midrule
        Car       & 70.27 & 0.00 & Building     & 73.69 & 0.00 \\
        Bicycle   &  0.77 & 0.00 & Fence        & 70.09 & 0.00 \\
        Truck     & 53.08 & 0.00 & Vegetation   & 66.81 & 0.00 \\
        Person    & 67.58 & 0.00 & Trunk        & 21.37 & 0.00 \\
        Road      & 73.24 & 0.00 & Terrain      & 67.74 & 0.00 \\
        Parking   & 19.42 & 0.00 & Pole         & 12.08 & 0.00 \\
        Sidewalk  & 59.69 & 0.00 & Traffic-sign & 11.87 & 0.00 \\
        \midrule
        \multicolumn{3}{l}{\textbf{mIoU (19 classes): 35.14}} &
        \multicolumn{3}{r}{\textbf{$\Delta$mIoU: 0.00}} \\
        \bottomrule
    \end{tabular}
\end{table}

\section{Additional Qualitative Results}
\label{app:qualitative}

\begin{figure}[t]
    \centering
    \includegraphics[width=0.9\linewidth]{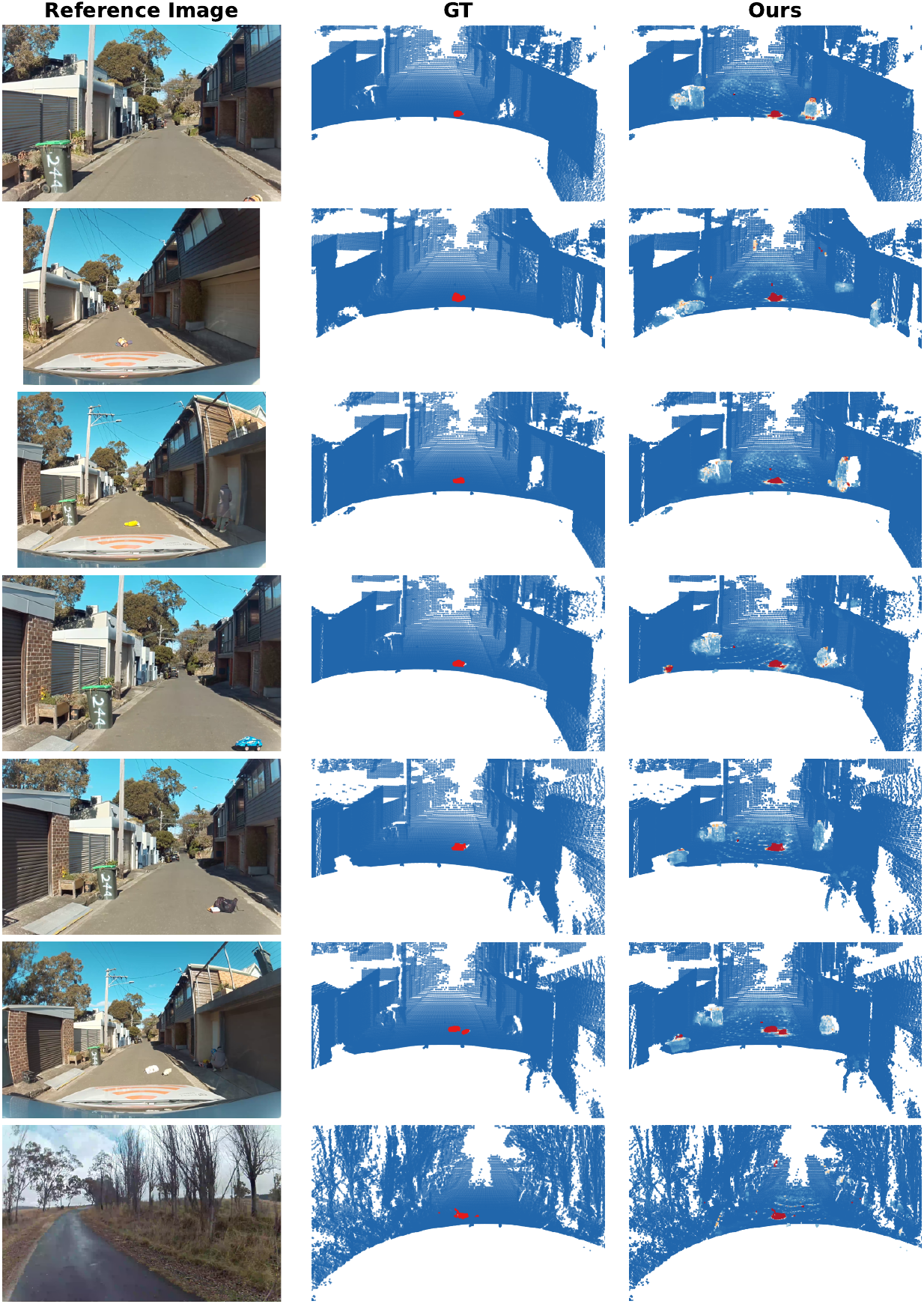}
\caption{\textbf{Additional qualitative results on STU validation.}
Left to right: reference image, ground-truth anomaly labels (GT),
and continuous point-wise anomaly score maps of NDP + RFA (Ours).
\textcolor{red}{Red} indicates higher anomaly scores (OOD), and
\textcolor{blue}{blue} indicates lower scores (ID).}
    \label{fig:app_stu_val}
\end{figure}

\begin{figure}[t]
    \centering
    \includegraphics[width=\linewidth]{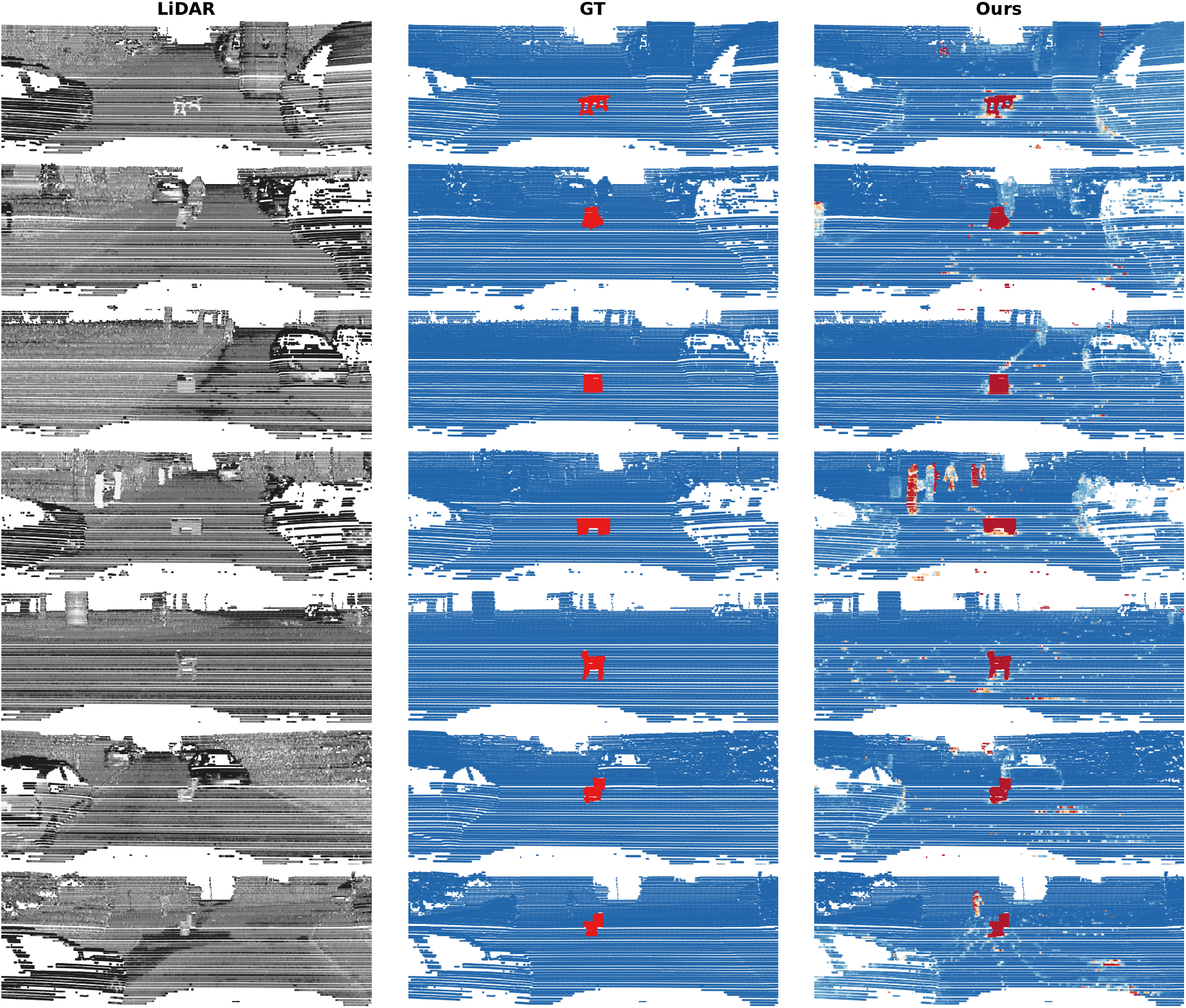}
\caption{\textbf{Qualitative results on SemanticKITTI-OOD (Single).}
Left to right: LiDAR intensity image, ground-truth anomaly labels
(GT), and anomaly scores of STU-adapted NDP + RFA (Ours) evaluated
directly without re-adaptation. \textcolor{red}{Red} indicates higher
anomaly scores (OOD), and \textcolor{blue}{blue} indicates lower
scores (ID).}
    \label{fig:app_sk_single}
\end{figure}

\begin{figure}[t]
    \centering
    \includegraphics[width=\linewidth]{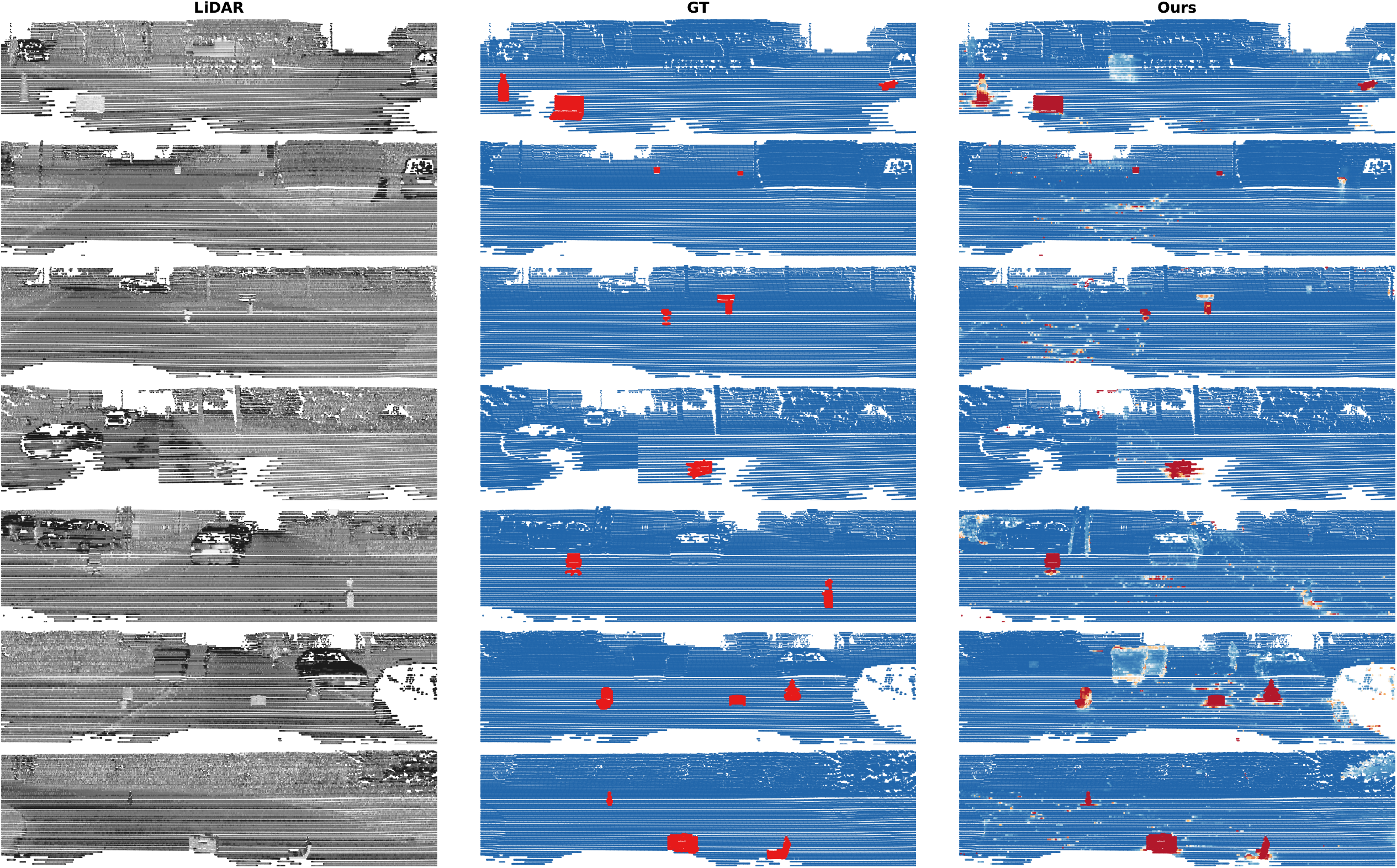}
\caption{\textbf{Qualitative results on SemanticKITTI-OOD (Multi).}
Left to right: LiDAR intensity image, ground-truth anomaly labels
(GT), and anomaly scores of STU-adapted NDP + RFA (Ours) evaluated
directly without re-adaptation under multi-object anomaly scenes.
\textcolor{red}{Red} indicates higher anomaly scores (OOD), and
\textcolor{blue}{blue} indicates lower scores (ID).}
    \label{fig:app_sk_multi}
\end{figure}

Figures~\ref{fig:app_stu_val}--\ref{fig:app_sk_multi} present additional
point-wise anomaly score visualizations across STU validation and
SemanticKITTI-OOD (Single and Multi), using the same STU-adapted
checkpoints evaluated in Tables~\ref{tab:stu_main} and~\ref{tab:semantickitti_ood}
without re-adaptation.
Across both in-domain road hazards and cross-benchmark synthetic
objects, RFA consistently suppresses false-positive responses on complex
background structures while preserving clear anomaly responses on OOD
regions.

\section{Limitations}
\label{app:limitations}

While RFA achieves strong false-positive suppression with strictly
preserved semantic predictions ($\Delta\mathrm{mIoU}=0.00$), we note
three limitations that suggest directions for future work:

\noindent\textbf{Road-Surface Scope of Synthetic Supervision.}
Debiased OE synthesizes anomalies exclusively by deforming valid road
points, which provides realistic supervision for road-borne hazards but
offers limited coverage for rare unknown objects whose geometry or
placement departs substantially from road surfaces (e.g., overhanging or
non-ground structures).
This inductive bias explains the tail trade-off observed on the STU
test set (Table~\ref{tab:stu_main}), where strong suppression of
background false alarms slightly reduces AP ($61.31\%$ to $58.70\%$)
and increases FPR at the extreme $99\%$ recall operating point
(Table~\ref{tab:RFA_operating_points}).
Incorporating diverse off-road and volumetric synthetic priors is a
promising extension.

\noindent\textbf{Inference Overhead of Multi-Branch Sparse Convolutions.}
Although the Context Adapter adds only $0.27$--$0.35$\,M parameters,
its parallel dilated sparse convolutions incur runtime neighborhood
lookups and intermediate activation buffers, increasing single-scan
latency on NDP ($49.95$\,ms to $68.62$\,ms) and peak memory on LIDO
($0.53$\,GB to $1.17$\,GB) in Table~\ref{tab:efficiency}.
Structural re-parameterization or fused sparse-kernel implementations
could reduce this deployment overhead.

\noindent\textbf{Ceiling of Frozen Scorer Parameterization.}
Under our scorer-constrained design, RFA freezes the backbone, semantic
head, and OOD scoring function $\mathcal{G}$ to guarantee unchanged
semantic predictions and preserve pretrained scoring rules.
Consequently, adaptation quality remains bounded by the capacity of
the frozen feature space and scorer, particularly when adapting weaker
inlier-only baselines such as LIDO compared to distribution-prior
detectors like NDP.
\end{document}

\end{document}